\documentclass{article} 
\usepackage{iclr2027_conference}
\usepackage{iftex}
\ifXeTeX
  \usepackage{fontspec}
\else
  \usepackage{times}
\fi

\usepackage{amsmath,amsfonts,bm}

\def\eqref#1{equation~\ref{#1}}

\def\1{\bm{1}}

\DeclareMathAlphabet{\mathsfit}{\encodingdefault}{\sfdefault}{m}{sl}
\SetMathAlphabet{\mathsfit}{bold}{\encodingdefault}{\sfdefault}{bx}{n}

\usepackage{hyperref}
\usepackage{url}
\usepackage{graphicx}
\usepackage{subcaption}
\usepackage{wrapfig}
\usepackage{booktabs}
\usepackage{amssymb}
 \usepackage{amsmath}
 \usepackage{xcolor}
\usepackage[normalem]{ulem}
\usepackage{multirow}

\title{SPM-Nav: Persistent Space--Portal Memory for Zero-Shot Object Navigation}

\author{Yi Liu, Hongda Zhang, Zhongxue Gan, and Chun Ouyang\\
Fudan University, Shanghai, China}

\iclrfinalcopy
\begin{document}

\maketitle
\lhead{}

\begin{abstract}

Zero-shot object navigation requires long-horizon search in unseen environments, where effective decisions depend on both target likelihood and accumulated search history. However, existing spatial representations often leave search evidence and progress fragmented, limiting the persistence and reuse of search experience across revisits.
To address this issue, SPM-Nav presents a zero-shot object navigation framework centered on Persistent Space–Portal Memory. 
Each Space maintains a persistent regional search state that consolidates regional semantics, target evidence, historical observations, negative evidence, and search progress across locations and viewpoints.
Portals represent traversal-validated inter-Space transitions and preserve reusable connectivity between regions.
Building upon this memory, Adaptive Space Search dynamically adjusts local search effort according to accumulated Space states, reducing redundant inspection while preserving essential inter-region connectivity.
SPM-Nav is evaluated on HM3D-v1, HM3D-v2, and MP3D, achieving success rates of 70.6\%, 83.8\%, and 55.7\%, respectively. 
 \textcolor{black}{Component ablations and mechanism analyses provide complementary evidence for the roles of persistent search states, reusable inter-Space transitions, and memory-conditioned adaptive allocation.}
 \end{abstract}

\section{Introduction}
\label{sec:introduction}

Zero-Shot Object Navigation (ZSON) requires embodied agents to autonomously explore unseen environments and locate target instances specified by object categories~\cite{batra2020objectnav, kuang2024openfmnav}. Recent advances in open-vocabulary vision models and vision-language models have substantially improved agents' ability to estimate target relevance from visual observations and environmental context, enabling navigation without task-specific training for target categories~\cite{zhou2023esc,yokoyama2024vlfm,zhang2025apexnav}. However, object search is inherently a long-horizon process. Since target-related evidence is often distributed across different locations and viewpoints, effective decisions depend not only on where the target may be, but also on what has already been searched. Agents must therefore turn observations accumulated throughout exploration into reusable search experience.

\begin{figure*}[t]
    \centering
    \includegraphics[width=0.8\textwidth]{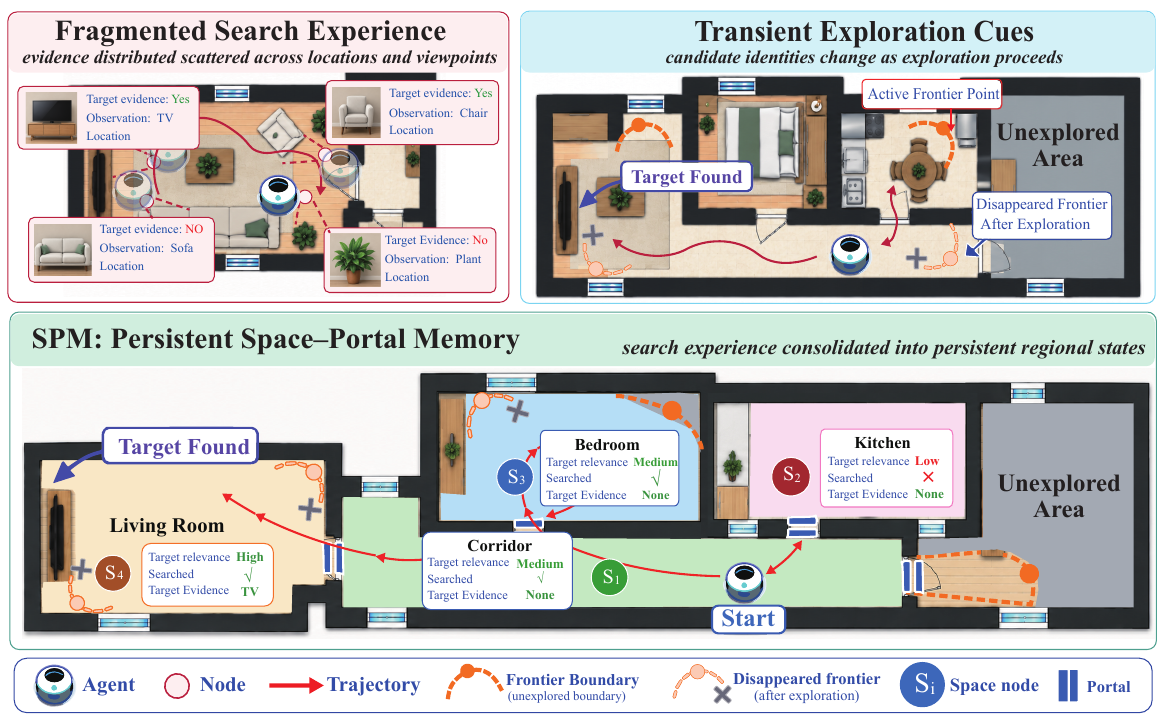}
    \caption{\textbf{From Fragmented Search Experience to Persistent Space--Portal Memory.}
Observations collected from different locations and viewpoints associated with the same Space can remain fragmented when exploration decisions rely on transient cues such as frontiers~\cite{zhao2025imaginenav}.
SPM-Nav consolidates such evidence and search progress into persistent Space states, while Portals preserve validated inter-Space transitions and reusable connectivity across regions.
}
\vspace{-0.5cm}
\label{fig:frontier_vs_space}
\end{figure*}

Existing spatial representations organize geometry, semantics, and navigation experience through metric and semantic maps~\cite{he2026building} or topological graphs, effectively supporting local navigation and long-range planning~\cite{chaplot2020object,an2025etpnav}. 
\textcolor{black}{However, target-related observations may be collected from different locations and viewpoints within the same physical region, while exploration decisions are often tied to frontier candidates derived from the evolving explored--unexplored boundary. As exploration proceeds, these candidates may shift, split, merge, or disappear, making it difficult to consistently associate accumulated search evidence and progress with a persistent regional representation~\cite{yamauchi1997frontier}. Recent work has also explored more persistent frontier representations to improve the continuity of exploration guidance~\cite{gao2026drivenav}.}
\textcolor{black}{This issue is particularly important for object search, where semantic relevance alone does not indicate whether further inspection remains worthwhile or how thoroughly a region has already been searched. Observations collected from different viewpoints provide partial evidence about the target, but without a persistent regional search state, previously accumulated evidence and search effort cannot be effectively reused to guide subsequent search decisions during revisits. }
Figure~\ref{fig:frontier_vs_space} illustrates this distinction: whereas frontier-based exploration represents transient exploration opportunities, SPM-Nav consolidates regional observations and search progress into persistent Space states while maintaining reusable inter-Space connectivity through Portals.

To address this problem, SPM-Nav is introduced as a zero-shot object navigation framework centered on \textbf{Persistent Space--Portal Memory}.  
Each \textbf{Space} is maintained as a persistent region-level unit rather than an individual navigation location, and consolidates regional semantics, target evidence, historical observations, negative evidence, and search progress across locations, viewpoints, and exploration stages. This allows accumulated search experience to remain associated with the same region and inform subsequent search decisions.
Region-level search states alone are insufficient, since regions that no longer warrant further inspection may still be important for reaching other parts of the environment. SPM-Nav therefore introduces \textbf{Portals} to represent traversable region transitions, such as doorways and openings, which are retained after traversal validation. Portals separate the search states of adjacent Spaces while preserving reusable inter-region connectivity. 
Together, Spaces and Portals maintain both persistent regional search states and the transition structure required for subsequent exploration.
\textcolor{black}{Building on Persistent Space--Portal Memory, SPM-Nav
further introduces \textbf{Adaptive Space Search}, which
adjusts local search effort according to accumulated
Space states. Specifically, the persistent Space state
determines whether and how much further local inspection
is warranted, while confirmed Portals allow the agent to
continue toward unexplored or relevant regions even when
local inspection is no longer necessary. By accounting
for accumulated search evidence and previously consumed
search effort, this process reduces redundant inspection
without prematurely terminating inter-region exploration.}

The main contributions are summarized as follows:
\begin{enumerate}
\item \textbf{Persistent Space--Portal Memory.}
A persistent spatial memory is introduced for zero-shot object navigation that consolidates accumulated search experience into region-level search states while preserving validated and reusable inter-Space transitions.
\item \textbf{Memory-Conditioned Adaptive Space Search.}
Building on the proposed memory, Adaptive Space Search regulates local exploration effort according to regional relevance and accumulated search states, while preserving necessary inter-region connectivity.
\item \textbf{Comprehensive Evaluation and Analysis.}
Experiments on three ObjectNav benchmarks, together with component ablations and mechanism analyses, validate persistent search-state reuse, reusable inter-Space connectivity, and memory-conditioned adaptive search.
\end{enumerate}

\section{Related Work}
\label{sec:related-work}

\textbf{Spatial Memory and Structured Representations.}
Metric and semantic maps aggregate geometry and scene semantics into a unified spatial map~\cite{chaplot2020object}, while topological approaches organize navigation experience around landmarks, viewpoints, or waypoints for long-range planning~\cite{kim2023tsgm,chen2022duet,an2025etpnav}. 
BSC-Nav combines landmark memory with trajectory-based allocentric cognitive maps to support subsequent navigation and reasoning~\cite{ruan2026bscnav}.  
\textcolor{black}{DRIVE-Nav introduces temporally persistent, path-grounded directional representations for frontier candidates to improve exploration efficiency~\cite{gao2026drivenav}. While both methods preserve exploration information over time, they differ in the unit of persistence: DRIVE-Nav maintains persistent, path-grounded direction candidates, whereas SPM-Nav maintains persistent region-level search states across multiple viewpoints and revisits.}
\textcolor{black}{TopoNav constructs a topological graph based on robot-reached waypoints, associating each node with local spatial and semantic information to guide exploration and waypoint selection~\cite{liu2025toponav}.}
\textcolor{black}{
EvoMemNav organizes memory through a hierarchical Room--View--Object structure, where Room nodes index associated View and Object memories, and experience-driven updates refine navigation priors~\cite{ge2026evomemnav}.}
\textcolor{black}{ 
In contrast, SPM-Nav represents each identified region as a persistent Space node that stores its regional semantics and aggregates observations across multiple waypoints and viewpoints. For a given target category, each Space additionally maintains the corresponding target relevance, accumulated negative evidence, and consumed local-search effort. This information is used to determine whether further local inspection is warranted and how much search budget should be allocated to the region. 
Rather than merely encoding adjacency, a confirmed Portal in SPM-Nav serves as a stateful and spatially localized transition representation, explicitly linking its source and destination Spaces through navigable anchors on both sides. Confirmed Portals are subsequently used to update Space membership and guide inter-Space navigation and recovery. This design separates the decision of whether to continue inspecting a region from the decision of whether to traverse it to reach other regions.}

\textbf{Zero-Shot Object Navigation and Semantic Exploration.}
Training-free zero-shot object navigation methods leverage pretrained visual-semantic models to guide exploration without task-specific training~\cite{gadre2023cows,zhou2023esc,yokoyama2024vlfm}. Recent approaches further improve navigation through structured semantic reasoning and adaptive use of semantic and geometric cues~\cite{gong2026stairway,zhang2025apexnav}.
\textcolor{black}{ASCENT employs LLM-driven coarse-to-fine exploration to guide semantic and geometric search decisions~\cite{gong2026stairway}. 
Building upon its open-source navigation pipeline, SPM-Nav replaces the LLM-based exploration component with an explicit state-based search policy. Related studies explore multimodal representation learning, world modeling, and multi-agent collaboration~\cite{TSD,TSDA,GCL,DBR,CLCR,AHRA,PSM-WSM,HSL-TMM}. Persistent Space states regulate whether and how much further local inspection is warranted, while confirmed Portals preserve inter-region navigation even after local inspection terminates. This separates regional search allocation from inter-region navigation.}

\section{Method}
\label{sec:method}

\subsection{Overview}
\label{sec:overview}

\begin{figure*}[t]
    \centering
    \includegraphics[width=0.9\textwidth]{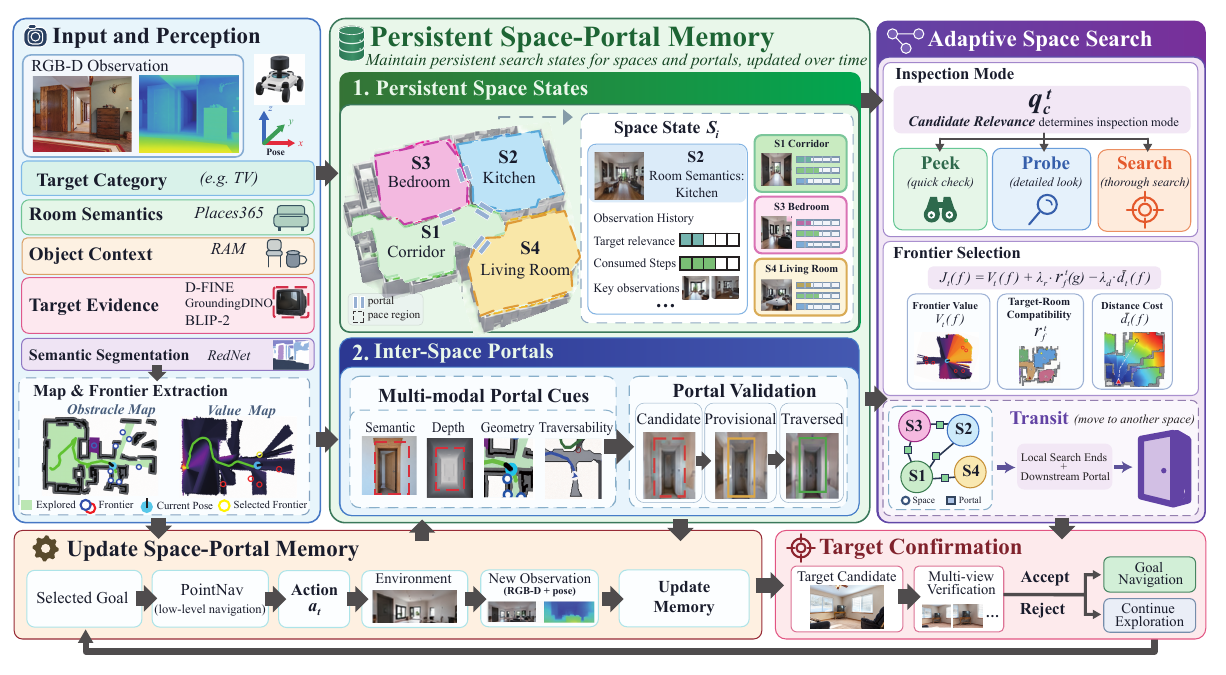}
    \caption{\textbf{Overview of SPM-Nav.}
SPM-Nav constructs a Persistent Space--Portal Memory from online RGB--D perception and mapping. Spaces aggregate persistent region-level search states, while Portals encode validated and reusable inter-Space transitions. Adaptive Space Search queries this memory to regulate inspection depth, local frontier selection, and connectivity-preserving Transit. Selected navigation goals are executed by a pretrained PointNav policy, while observations and target verification continuously update the memory, forming a closed-loop navigation process.
    }
    \label{fig:spm_nav_overview}
    \vspace{-0.3cm}
\end{figure*}

Given a target object category \(g\), SPM-Nav explores an unseen environment from continuous RGB--D observations and agent poses, with the goal of navigating to a target instance.
Figure~\ref{fig:spm_nav_overview} illustrates the overall framework. Online perception and mapping provide regional semantics, target evidence, and local exploration candidates. SPM-Nav accumulates regional information in a Persistent Space--Portal Memory, while Adaptive Space Search uses the resulting memory states together with current exploration candidates to regulate local inspection and inter-Space navigation. Selected navigation goals are executed by a pretrained PointNav policy, and the resulting observations are fed back to update the memory, forming a closed-loop exploration process.
The memory is incrementally maintained and represented at time step $t$ as:
\begin{equation}
    \mathcal{M}^{SP}_t
    =
    \left(
        \mathcal{S}_t,
        \mathcal{P}_t
    \right),
    \label{eq:space_portal_memory}
\end{equation}
where $\mathcal{S}_t$ and $\mathcal{P}_t$ denote the sets of Spaces and Portals established by time step $t$, respectively.
A \textbf{Space} is a persistent region-level unit rather than an individual observation or navigation location, and aggregates regional semantics, target evidence, historical observations, and search progress collected across locations and viewpoints.
A \textbf{Portal} is an explicitly localized and traversal-validated inter-Space transition that preserves reusable connectivity together with navigable anchors on both sides.
In this way, region-level search states and their inter-region connectivity are jointly organized within a persistent memory.
Building on this memory, \textbf{Adaptive Space Search} regulates local search effort and inter-Space transitions according to accumulated Space states.
Selected navigation goals are executed by a pretrained PointNav policy, and newly acquired observations are used to update the Space--Portal Memory, forming a closed-loop online exploration process.

\subsection{Persistent Space--Portal Memory}
\label{sec:space_portal_memory}
Persistent Space--Portal Memory couples persistent regional search states with validated inter-Space transitions. Spaces maintain accumulated search information within regions, while Portals define their transition boundaries and reusable connectivity.

\subsubsection{Persistent Space States}
\label{sec:persistent_space_states}

SPM-Nav uses Spaces as persistent region-level units of search state. Unlike viewpoint- or location-based topological representations, changes in robot pose, observation viewpoint, or local navigation position do not by themselves instantiate new Spaces.

\paragraph{Space Formation and Identity Maintenance.}
A new Space hypothesis is introduced only when the agent encounters evidence of an inter-region transition. The hypothesis is initially maintained provisionally, while subsequent observations accumulate its spatial support and regional semantics before the Space is stabilized. Observations are associated with an existing Space when they remain consistent with its accumulated spatial support and no confirmed inter-region transition has been crossed. The active Space is switched only after such a transition is confirmed.
Once stabilized, an existing Space identity is reused when the region is re-associated during subsequent revisits, allowing previously accumulated observations and search states to remain available for future decisions. 
Detailed association and stabilization criteria are provided in Appendix~\ref{app:implementation_details}.
The state of the $i$-th Space at time step $t$ is defined as
\begin{equation}
    S_i^t
    =
    \left(
        p_i^t,
        \mathcal{V}_i^t,
        s_i^t(g),
        z_i^t,
        B_i^t,
        L_i^t,
\mathcal{H}_i^t,
\mathcal{X}_{i,\mathrm{neg}}^t
    \right),
    \label{eq:space_state}
\end{equation}
where $p_i^t$ denotes the regional semantics accumulated over time,
$\mathcal{V}_i^t$ is the set of valid historical observations,
and $s_i^t(g)$ denotes the persistent relevance of the Space to target category $g$.
The variables $z_i^t$, $B_i^t$, and $L_i^t$ denote the search priority, local search budget, and consumed local-search steps, respectively.
\textcolor{black}{The sets $\mathcal{H}_i^t$ and $\mathcal{X}_{i,\mathrm{neg}}^t$ store distinct negative viewing directions and observation positions, respectively.}

\noindent\textbf{Regional Semantics and Target Relevance.}
To reduce the sensitivity of single-frame scene recognition to viewpoint variation and limited field of view, SPM-Nav combines scene semantics from Places365 with object context extracted by RAM to obtain the room-semantic distribution $\tilde{p}_t$ for the current observation.
Valid observations associated with the same Space are continuously aggregated into persistent regional semantics $p_i^t$.
\textcolor{black}{For target category \(g\), let \(\pi_g(r)\) denote the target–room co-occurrence prior adopted~\cite{gong2026stairway}, which captures the statistical compatibility between the target category and room category \(r\) based on offline dataset statistics. This prior is precomputed and fixed during evaluation (detailed in Appendix~\ref{app:implementation_details}). 
We define the compatibility between a room-semantic distribution \(p\) and the target prior as:}
\begin{equation}
    \operatorname{Compat}(p,\pi_g)
    =
    \frac{
        \displaystyle
        \sum_{r\in\mathcal{R}} p(r)\pi_g(r)
    }{
        \displaystyle
        \max_{r\in\mathcal{R}}\pi_g(r)
    },
    \label{eq:semantic_compatibility}
\end{equation}
where $\mathcal{R}$ denotes the set of room-semantic categories.

The observation-level compatibility score is recursively updated with the
historical relevance using an exponentially weighted moving average
(EWMA)~\cite{qi2026mernav}, yielding the Space-level target relevance:
\begin{equation}
    s_i^t(g)
    =
    (1-\lambda)s_i^{t-1}(g)
    +
    \lambda\,
    \operatorname{Compat}
    \left(
        \tilde{p}_t,\pi_g
    \right),
    \label{eq:space_target_relevance}
\end{equation}
where $\lambda\in(0,1]$ controls the update weight of the current observation.
\textcolor{black}{For a newly initialized Space, its initial relevance is set to the compatibility score of its first valid observation. Subsequent updates are performed whenever a new valid observation is associated with the Space.}
Here, $p_i^t$ represents persistent regional semantics that are independent of the current target category, whereas $s_i^t(g)$ captures the persistent target relevance of Space $S_i$ with respect to target category $g$.

\paragraph{Search Evidence and Progress.}

Semantic relevance reflects the potential search value of a region, but does not indicate how thoroughly the region has already been inspected.
SPM-Nav therefore maintains valid historical observations acquired from distinct positions and viewing directions:
\begin{equation}
    \mathcal{V}_i^t
    =
    \left\{
        \left(
            \mathbf{x}_k,
            \theta_k,
            e_k
        \right)
    \right\}_{k\in\mathcal{K}_i^t},
    \label{eq:space_observation_memory}
\end{equation}
where $\mathbf{x}_k$, $\theta_k$, and $e_k$ denote the observation position, viewing direction, and visual target evidence, respectively.
\textcolor{black}{Negative evidence is accumulated using two separate sets of independent viewing directions and observation positions. Their corresponding counts, $N_i^t$ and $M_i^t$, are updated independently for valid negative observations. The priority-dependent stopping rule uses the number of independent negative viewing directions, with an additional position-count requirement for HIGH-priority Spaces (Appendix~\ref{app:implementation_details}).}
Such evidence indicates that the region has been inspected from distinct informative positions or viewing directions without obtaining sufficient support for the target.
Meanwhile, $L_i^t$ continuously records the number of local-search steps already executed within the current Space, which is later used to determine its remaining search budget (see Sec.~\ref{sec:space_level_search}).
These states are persistently associated with the Space identity, allowing previously accumulated search progress to be directly reused upon revisiting the region.

\subsubsection{Inter-Space Portals}
\label{sec:inter_space_portals}

\textcolor{black}{To maintain explicit transition information alongside
persistent Space states, SPM-Nav represents each
inter-Space transition as a \textbf{Portal}.
Each confirmed Portal explicitly records the physical
transition location, the source and destination Spaces,
navigable anchors on both sides, and its confirmation state.
Importantly, traversal confirmation determines when the
active Space switches: before confirmation, observations
remain associated with the source Space; afterward,
subsequent observations are assigned to the destination
Space.
}
Potential Portals are proposed using complementary semantic, depth, local geometric, and traversability cues, including doorway/opening semantics, opening structures observed in RGB--D input, local transition geometry, and navigability on both sides of the transition.

To reduce incorrect spatial partitioning caused by transient perception errors, SPM-Nav adopts \textbf{delayed commitment} for Portal construction.
A candidate transition is first validated by subsequent observations and traversability evidence, while navigable anchors on both sides are identified as the agent approaches the transition.
The relation is stored as a persistent inter-Space transition only after an actual traversal has been confirmed.
The $j$-th Portal is represented as
\begin{equation}
    P_j^t
    =
    \left(
        \mathbf{q}_j,
        S_j^{-},
        S_j^{+},
        \mathbf{a}_j^{-},
        \mathbf{a}_j^{+},
        \sigma_j^t
    \right),
    \label{eq:portal_state}
\end{equation}
where $\mathbf{q}_j$ denotes the transition location,
$S_j^{-}$ and $S_j^{+}$ denote the Spaces on the two sides of the Portal,
$\mathbf{a}_j^{-}$ and $\mathbf{a}_j^{+}$ are the corresponding navigable anchors,
and $\sigma_j^t$ denotes the confirmation state.

Before traversal is confirmed, newly acquired observations continue to update the source Space $S_j^{-}$.
After the transition is confirmed, subsequent semantic observations, target evidence, and search progress are associated with the destination Space $S_j^{+}$.
Once confirmed, a Portal persistently retains its two-sided anchors and transition relation, allowing the connection to be directly reused during subsequent revisits, inter-Space navigation, and recovery.

\subsection{Adaptive Space Search}
\label{sec:adaptive_space_search}

Persistent Space--Portal Memory maintains continuously updated search states for different regions.
Based on these states, SPM-Nav employs \textbf{Adaptive Space Search} to regulate local search effort across regions while distinguishing regional search value from inter-region transit value.

\subsubsection{Adaptive Inspection of Candidate Regions}
\label{sec:candidate_adaptive_inspection}

For a candidate region $c$ that has not yet formed a stable Space, SPM-Nav estimates its search relevance by combining room semantics, object context, direct target evidence, and observation history:
\begin{equation}
    q_c^t
    =
    w_r r_c^t
    +
    w_o o_c^t
    +
    w_v v_c^t
    +
    w_h h_c^t,
    \qquad
    \sum_{\ell\in\{r,o,v,h\}}w_\ell=1,
    \label{eq:candidate_relevance}
\end{equation}
\textcolor{black}{where $r_c^t$, $o_c^t$, and $v_c^t$ represent room-semantic compatibility, object-context compatibility, and direct target evidence, respectively. The term $h_c^t$ decreases as the number of distinct observation steps associated with candidate region $c$ increases, reducing the contribution of previously observed candidates to the relevance score. Its computation and the observation-counting rule are provided in Appendix~\ref{app:implementation_details}.}
According to $q_c^t$, the system adjusts inspection intensity among \textbf{Peek}, \textbf{Probe}, and \textbf{Search}.
\textcolor{black}{Peek collects low-cost observations near the region entrance, Probe obtains additional evidence through limited entry, and Search performs more thorough local exploration. 
For newly encountered candidates, the agent first
performs Peek and recomputes $q_c^t$ using the
additional observation. Candidates with updated
relevance below $0.30$ are deferred, those with
relevance between $0.30$ and $0.60$ proceed to Probe,
and those with relevance of at least $0.60$ proceed
to Search.
Once Search is initiated, it is maintained until completion or explicit termination, rather than being downgraded solely due to subsequent changes in relevance (Appendix~\ref{app:implementation_details}).}

\subsubsection{Space-level Search and Connectivity-Preserving Transit}
\label{sec:space_level_search}

Once a candidate region forms a stable Space, its subsequent search effort is jointly determined by persistent target relevance and accumulated search state.
To suppress priority chattering near decision boundaries, SPM-Nav updates the
Space priority through a state-dependent hysteretic mapping~\cite{hespanha2003hysteresis}:
\begin{equation}
    z_i^t
    =
    Q
    \left(
        s_i^t(g),
        z_i^{t-1}
    \right)
    \in
    \left\{
        \mathrm{LOW},
        \mathrm{MEDIUM},
        \mathrm{HIGH}
    \right\},
    \label{eq:space_priority}
\end{equation}
which prevents frequent switching caused by small relevance fluctuations near priority boundaries.
\textcolor{black}{The exact transition thresholds and hysteresis margins are provided in Appendix~\ref{app:implementation_details}.}
Higher search priorities are assigned larger local-search budgets $B(z_i^t)$.
If the current Space has already consumed $L_i^t$ local-search steps, its remaining budget is
\begin{equation}
    B_{i,\mathrm{rem}}^t
    =
    \max
    \left(
        0,
        B(z_i^t)-L_i^t
    \right).
    \label{eq:remaining_budget}
\end{equation}
Here, $B_i^t=B(z_i^t)$ denotes the allocated budget associated with the current Space priority.
Accordingly, newly acquired target evidence can adjust the amount of future search effort through the updated priority, while previously consumed search cost is preserved across revisits. 
In addition to the remaining budget, accumulated negative evidence  provides an early-stopping signal when the region has already been sufficiently inspected without obtaining target support.
\textcolor{black}{The corresponding validity criteria and priority-dependent stopping rules are provided in Appendix~\ref{app:implementation_details}.}
During local Search, SPM-Nav separates Space-level search allocation from local frontier selection. The Space state determines whether Search should continue and how much search effort remains, while frontiers serve as local navigation candidates within the current Space. 
For a candidate frontier $f$, let $V_t(f)$ denote its exploration value estimated by the vision-language model,
$r_f^t=\operatorname{Compat}(p_f^t,\pi_g)$ denote its target--room compatibility,
and $\bar{d}_t(f)$ denote its normalized navigation cost.
The local frontier score is defined as
\begin{equation}
    J_t(f)
    =
    V_t(f)
    +
    \lambda_r r_f^t
    -
    \lambda_d \bar{d}_t(f),
    \label{eq:frontier_score}
\end{equation}
The highest-scoring frontier is then selected as the next local navigation goal.

When local Search terminates due to limited remaining budget or sufficient negative evidence, SPM-Nav may still preserve the current Space for inter-region navigation. If an existing Portal leads to an unvisited or still relevant downstream Space, the agent switches to Transit and navigates toward the corresponding Portal anchor, avoiding further local inspection while preserving connectivity to downstream regions. 
\textbf{If no suitable forward Portal is available, the agent
performs Backtracking to resume exploration from an
earlier region.}
Backtrack is used only for navigation recovery rather than as an independent search behavior.

\section{Experiments}\label{sec:experiments}

\noindent\textbf{Datasets and Evaluation Protocol.}
SPM-Nav is evaluated on HM3D-v1~\cite{ramakrishnan2021hm3d}, HM3D-v2~\cite{yadav2023hm3dsem}, and MP3D~\cite{chang2017matterport3d} in Habitat~\cite{savva2019habitat}.
HM3D-v1 contains 2,000 validation episodes from 20 scenes with six target categories, while HM3D-v2 contains 1,000 episodes from 36 scenes using the same target categories.
MP3D contains 2,195 validation episodes from 11 scenes with 21 target categories.
SPM-Nav performs online navigation using only pretrained models, without task-specific training or fine-tuning on the evaluation environments.
The maximum episode length is set to 500 steps, and an episode is considered successful when the agent issues the STOP action within 1.0~m of the target.

\noindent\textbf{Evaluation Metrics.}
Success Rate (SR) and Success weighted by Path Length (SPL) are used as the primary evaluation metrics~\cite{anderson2018evaluation}.
For the core ablations, the average number of executed actions (Avg. Steps) is additionally reported, while SoftSPL is included in the connectivity analysis.
SR, SPL, and SoftSPL are reported as percentages (\%).
For the HM3D-v2 core ablations, all variants are
evaluated on the same episodes using paired comparisons.
The reported $\Delta$SPL and $\Delta$Steps are computed as
$M_{\mathrm{ablated}}-M_{\mathrm{full}}$, and 95\%
confidence intervals are estimated using 10,000
episode-level paired bootstrap resamples.
Paired differences in SR are evaluated using the
exact McNemar test.
\textcolor{black}{For MP3D, we additionally report core-component
ablation results to examine whether the observed
performance trends generalize across benchmarks;
statistical significance tests are not reported
for these MP3D comparisons.}
All remaining mechanism analyses are conducted on a fixed 50-episode diagnostic subset.

\noindent\textbf{Implementation Details.}
Places365 is used to estimate room semantics, RAM provides
contextual semantic cues, D-FINE and Grounding DINO are used
for object detection, MobileSAM provides instance-level
object segmentation, RedNet provides semantic segmentation,
and BLIP-2 is used for visual--language target verification
and frontier exploration-value estimation.
Visual perception is combined with online geometric mapping, frontier extraction, and a pretrained PointNav policy to update the Space--Portal memory and execute navigation.
SPM-Nav does not rely on an LLM for high-level exploration planning or navigation-goal generation.
The only explicit semantic prior used by the exploration policy is the precomputed target--room co-occurrence prior.
All experiments are conducted on a single NVIDIA RTX 4090 GPU.
\textcolor{black}{All algorithmic parameters are fixed across HM3D-v1, HM3D-v2, and MP3D, without scene-specific or dataset-specific hyperparameter tuning.}
Additional implementation details and search settings are provided in Appendix~\ref{app:implementation_details}.

\begin{table*}[!ht]
\caption{
Comparison with prior methods on HM3D-v1, HM3D-v2, and MP3D.
Best and second-best results among training-free methods are highlighted in bold and underline, respectively.
}
\label{table_sota_comparison} 
\begin{center}
\setlength{\tabcolsep}{3.8pt}
\renewcommand{\arraystretch}{1.08}
\resizebox{0.9\textwidth}{!}{
\begin{tabular}{l c l | l l | cc | cc | cc}
\hline
\textbf{Method}
& \textbf{Training-free}
& \textbf{Venue}
& \multicolumn{2}{c|}{\textbf{Foundation Models}}
& \multicolumn{2}{c|}{\textbf{HM3D-v1}}
& \multicolumn{2}{c|}{\textbf{HM3D-v2}}
& \multicolumn{2}{c}{\textbf{MP3D}}
\\
\cline{4-5}
\cline{6-7}
\cline{8-9}
\cline{10-11}
&
&
&
\textbf{Vision}
& \textbf{Language}
& \textbf{SR$\uparrow$}
& \textbf{SPL$\uparrow$}
& \textbf{SR$\uparrow$}
& \textbf{SPL$\uparrow$}
& \textbf{SR$\uparrow$}
& \textbf{SPL$\uparrow$}
\\
\hline

Uni-NaVid~\cite{zhang2025uninavid}
& $\times$
& RSS 2025
& -- & --
& -- & --
& 73.7 & 37.1
& -- & --
\\

ImagineNav~\cite{zhao2025imaginenav}
& $\times$
& ICLR 2025
& PolyOculus
& GPT-4o-mini
& 53.0 & 23.8
& -- & --
& -- & --
\\

CompassNav~\cite{li2026compassnav}
& $\times$
& ICLR 2026
& -- & --
& -- & --
& 61.6 & 27.8
& 42.0 & 17.5
\\

TrajRAG~\cite{wang2026trajrag}
& $\times$
& CVPR 2026
& -- & --
& -- & --
& 78.1 & 40.2
& 42.6 & 18.0
\\

\hline

CoW~\cite{gadre2023cows}
& $\checkmark$
& CVPR 2023
& -- & --
& -- & --
& -- & --
& 9.2 & 4.9
\\

L3MVN~\cite{yu2023l3mvn}
& $\checkmark$
& IROS 2023
& --
& RoBERTa-large
& 50.4 & 23.1
& 36.3 & 15.7
& 34.9 & 14.5
\\

VLFM~\cite{yokoyama2024vlfm}
& $\checkmark$
& ICRA 2024
& BLIP-2
& --
& 52.5 & 30.4
& 63.6 & 32.5
& 36.4 & 17.5
\\

SG-Nav~\cite{yin2024sgnav}
& $\checkmark$
& NeurIPS 2024
& LLaVA-1.6-7B
& GPT-4
& 54.0 & 24.9
& 49.6 & 25.5
& 40.2 & 16.0
\\

InstructNav~\cite{long2024instructnav}
& $\checkmark$
& CoRL 2024
& GPT-4V
& GPT-4
& -- & --
& 58.0 & 20.9
& -- & --
\\

BeliefMapNav~\cite{zhou2025beliefmapnav}
& $\checkmark$
& NeurIPS 2025
& -- & --
& -- & --
& -- & --
& 37.3 & 17.6
\\

ApexNav~\cite{zhang2025apexnav}
& $\checkmark$
& IEEE RA-L 2025
& BLIP-2
& DeepSeek-V3
& 59.6 & 33.0
& \underline{76.2} & 38.0
& 39.2 & 17.8
\\

WMNav~\cite{nie2025wmnav}
& $\checkmark$
& IROS 2025
& -- & --
& 58.1 & 31.2
& 72.1 & 33.3
& 45.4 & 17.2
\\

TopoNav~\cite{liu2025toponav}
& $\checkmark$
& arXiv 2025
& GLEE
& GPT-4o
& 60.1 & 34.6
& -- & --
& \underline{45.5} & 16.8
\\

MSGNav~\cite{huang2026msgnav}
& $\checkmark$
& CVPR 2026
& GPT-4o
& GPT-4o
& 63.0 & 31.4
& 74.1 & 33.4
& -- & --
\\

DRIVE-Nav \cite{gao2026drivenav}
& \checkmark
& IEEE RA-L 2026
& SAM3
& Qwen3-VL-8B
& 55.5 & \textbf{35.9}
& 72.4 & \textbf{41.3}
& 41.8 & \underline{22.6} \\

ASCENT~\cite{gong2026stairway}
& $\checkmark$
& IEEE RA-L 2026
& BLIP-2
& Qwen2.5-7B
& \underline{65.4} & 33.5
& -- & --
& 44.5 & 15.5
\\

EvoMemNav~\cite{ge2026evomemnav}
& $\checkmark$
& arXiv 2026
& YOLOv8-World + SAM
& Qwen3-VL-8B
& 59.2 & 33.6
& 63.8 & \underline{39.4}
& -- & --
\\

\hline

\textbf{SPM-Nav (Ours)}
& $\checkmark$
& --
&  BLIP-2
& --
& \textbf{70.6}
& \underline{34.8}
& \textbf{83.8}
& 37.6
& \textbf{55.7}
& \textbf{24.7}
\\
\hline

\end{tabular}
}
\end{center}
\vspace{-0.3cm}
\end{table*}

\begin{table*}[!ht]
\centering
\caption{
Comparison with a matched LLM-free frontier baseline and core-component ablations on HM3D-v2 and MP3D. The w/o Persistent Memory variant retains the Space–Portal structure but removes the historical search state stored in each Space.
}
\label{tab:core_ablation}
\resizebox{0.9\linewidth}{!}{
\begin{tabular}{lccc ccc ccc}
\toprule
Variant
& PSM & Portal & ASS
& \multicolumn{3}{c}{HM3D-v2}
& \multicolumn{3}{c}{\textcolor{black}{MP3D}} \\
\cmidrule(lr){5-7}
\cmidrule(lr){8-10}
& & &
& SR$\uparrow$
& SPL$\uparrow$
& Avg. Steps$\downarrow$
& SR$\uparrow$
& SPL$\uparrow$
& Avg. Steps$\downarrow$ \\
\midrule

\textcolor{black}{Matched LLM-free Frontier Baseline}
& $\times$ & $\times$ & $\times$
& 70.7 & 30.2 & 263.39
& 38.3 & 14.8 & 351.47 \\

w/o Persistent Memory
& $\times$ & \checkmark & \checkmark
& 82.1 & 37.2 & 231.57
& 53.6 & 24.2 & 322.83 \\

w/o Portals
& \checkmark & $\times$ & \checkmark
& 79.1 & 35.6 & 234.19
& 49.7 & 22.5 & 330.16\\

w/o Adaptive Search
& \checkmark & \checkmark & $\times$
& 81.8 & 36.4 & 226.17
& 52.4 & 23.6 & 315.59\\

\midrule
\textbf{Full SPM-Nav}
& \checkmark & \checkmark & \checkmark
& \textbf{83.8} & \textbf{37.6} & \textbf{218.17}
& \textbf{55.7} & \textbf{24.7} & \textbf{301.86} \\

\bottomrule
\end{tabular}
}
\end{table*}

\subsection{Comparison with Prior Methods}
\label{sec:with_Prior_Methods}

Table~\ref{table_sota_comparison} compares SPM-Nav with prior training-based and training-free methods on three ObjectNav benchmarks.
TopoNav~\cite{liu2025toponav} evaluates HM3D using the 2,000-episode, 20-scene split; we therefore report its results under HM3D-v1, while leaving HM3D-v2 unreported.
EvoMemNav~\cite{ge2026evomemnav} reports results on both standard HM3D splits but does not report MP3D results.
ImagineNav~\cite{zhao2025imaginenav} evaluates on the 20-scene HM3D validation split, so we report its results under HM3D-v1; it does not report HM3D-v2 or MP3D navigation results.
Although ImagineNav performs zero-shot open-vocabulary navigation on HM3D, we mark it as not training-free because its Where2Imagine ResNet-18 module is trained from scratch on Habitat-Web demonstrations.
Across the three benchmarks, SPM-Nav achieves SR/SPL scores of 70.6\%/34.8\% on HM3D-v1, 83.8\%/37.6\% on HM3D-v2, and 55.7\%/24.7\% on MP3D, demonstrating strong performance across different benchmark environments.
On HM3D-v1, SPM-Nav achieves the highest SR (70.6\%) among all methods with reported results, while its SPL of 34.8\% ranks second among training-free methods, slightly below DRIVE-Nav (35.9\%). On HM3D-v2, SPM-Nav obtains the highest SR (83.8\%) among all methods with reported results, outperforming all listed training-free baselines. Its SPL of 37.6\%, however, remains below DRIVE-Nav (41.3\%), EvoMemNav (39.4\%), and ApexNav (38.0\%), indicating room for further improvement in path efficiency. On MP3D, SPM-Nav achieves the best results in both SR (55.7\%) and SPL (24.7\%) among all methods with reported results, outperforming the previous best results of 45.5\% SR by TopoNav and 22.6\% SPL by DRIVE-Nav.
\textcolor{black}{Overall, these results show that SPM-Nav achieves the highest navigation success rate on both HM3D splits and the best overall performance on MP3D, while maintaining competitive path efficiency on HM3D-v1 and HM3D-v2. Its main advantage lies in improving target discovery success without consistently sacrificing path efficiency across benchmarks.}
Paired qualitative comparisons with ASCENT on identical navigation episodes
are provided in Appendix~\ref{app:paired_qualitative_ascent}.

\subsection{Ablation Studies}
 \label{subsection:ablation_studies}

\noindent\textbf{\textcolor{black}{Matched Baseline Comparison.}}
\textcolor{black}{To evaluate the overall contribution of SPM-Nav, we compare it with a matched LLM-free frontier-based baseline derived from the ASCENT codebase. The baseline uses the same perception and navigation pipeline but removes Persistent Space–Portal Memory and Adaptive Space Search. Further implementation details are provided in Appendix~\ref{app:ablation_details}.
Compared with the matched baseline, full SPM-Nav improves SR from 70.7\% to 83.8\% and SPL from 30.2\% to 37.6\% on HM3D-v2.
On MP3D, SR increases from 38.3\% to 55.7\%, while SPL increases from 14.8\% to 24.7\%. These results provide evidence of the overall benefits of SPM-Nav under matched perception and navigation settings.}

\noindent\textbf{Core-component ablation on HM3D-v2 and MP3D.}
We independently remove Persistent Space Memory, Inter-Space Portals, and Adaptive Space Search to examine the contribution of each component.
For \textit{w/o Persistent Memory},
the Space states and the structural information required for Portal construction are retained, while the historical state accumulated across visits is removed. This setting isolates the effect of persistent Space-level search memory without simultaneously disrupting the inter-Space topology.
\textcolor{black}{\textit{w/o Portals} measures the joint contribution of persistent inter-Space Portal representation and Portal-conditioned control, while retaining frontier/map-based movement and trajectory-based return.}
As shown in Table~\ref{tab:core_ablation}, the full SPM-Nav achieves 83.8\% SR and 37.6\% SPL while requiring the fewest actions on average.
\textcolor{black}{Removing Inter-Space Portals causes the largest overall degradation on HM3D-v2, with SPL decreasing by 2.00 percentage points and average executed steps increasing by 16.02. The SR difference is also statistically significant under the exact McNemar test ($p=1.10\times10^{-6}$). Detailed paired confidence intervals and statistical results for all component ablations are provided in Appendix~\ref{app:ablation_details}.}
\textcolor{black}{These results demonstrate that persistent inter-Space connectivity, together with its associated Portal-guided control, contributes to navigation success and path efficiency.}
\textcolor{black}{Removing Persistent Space Memory increases average executed steps by 13.40, while removing Adaptive Search increases them by 8.00. Their corresponding SPL differences are -0.40 and -1.20 percentage points, respectively, but the confidence intervals include zero. These results suggest that the primary contributions of these two components lie in reducing redundant inspection and improving search-effort allocation.}
\textcolor{black}{The component ablations on MP3D exhibit consistent trends with those on HM3D-v2. Removing Persistent Space Memory, Inter-Space Portals, and Adaptive Space Search decreases SR by 2.1, 6.0, and 3.3 percentage points, respectively, while increasing average executed steps by 20.97, 28.30, and 13.73. The corresponding SPL decreases are 0.5, 2.2, and 1.1 percentage points. Notably, Portal removal produces the largest degradation across all three metrics on both benchmarks. 
Overall, Persistent Space Memory reduces redundant inspection through historical-state reuse, Adaptive Space Search regulates local search effort according to regional relevance and accumulated evidence, and Inter-Space Portals preserve reusable inter-region connectivity, yielding the largest observed impact on navigation performance.
}

\begin{wraptable}{r}{0.4\linewidth}
\centering
\caption{
Persistent-memory behavior under Space revisits on the fixed 50-episode HM3D-v1 diagnostic subset.
}
\label{tab:persistent_memory_diagnostics}
\resizebox{\linewidth}{!}{%
\begin{tabular}{lcc}
\toprule
\textbf{Metric}
& \textbf{SPM-Nav}
& \textbf{w/o Persistent Memory} \\
\midrule
State Retained $\uparrow$ & \textbf{65/65} & 0/68 \\
Revisit Steps $\downarrow$ & \textbf{0.000} & 2.7 \\
Reactivation Rate $\downarrow$ & \textbf{0.00\%} & 36.76\% \\
\bottomrule
\end{tabular}}
\end{wraptable}

\subsection{Mechanism Analysis}
\textcolor{black}{The component ablations in Sec.~\ref{subsection:ablation_studies} evaluate overall navigation performance on HM3D-v2 and MP3D. To further examine the operation of individual mechanisms, we conduct mechanism-focused analyses of Space-state reuse, Portal traversal and reuse, and relevance-conditioned search allocation on a fixed diagnostic subset of 50 episodes randomly sampled from the HM3D-v1 validation set. These analyses provide mechanism-level evidence, while conclusions regarding overall navigation performance are drawn from the full-benchmark component ablations.
}

\subsubsection{Space--Portal Memory}

\paragraph{Persistence under Revisits.}

\begin{wraptable}{r}{0.4\linewidth}
\vspace{-3\baselineskip} 
\centering
\caption{Portal reuse and recovery on the fixed 50-episode HM3D-v1 diagnostic subset.}
\label{tab:portal_analysis}
\resizebox{\linewidth}{!}{%
\begin{tabular}{@{}lcc@{}}
\toprule
\textbf{Metric}
& \textbf{SPM-Nav}
& \textbf{w/o Portals} \\
\midrule
Confirmed Portals             & 53            & N/A \\
Portal Traversals             & 112           & N/A \\
Reuse Events                  & 59            & N/A \\
Reused Portals                 & 19            & N/A \\
Reuse Rate                    & 35.85\%       & N/A \\
Backtracks $\downarrow$        & \textbf{10}   & 18  \\
Backtrack Steps $\downarrow$   & \textbf{175}  & 332 \\
\bottomrule
\end{tabular}%
}
\end{wraptable}

The analysis examines whether Persistent Space Memory enables previously accumulated search experience to be preserved and reused when a Space is revisited.
The evaluation is conducted on the fixed 50-episode HM3D-v1 diagnostic subset. To isolate the effect of persistent search states, \textit{w/o Persistent Memory} retains Space identity and the Portal connectivity structure, while clearing the previously accumulated search state upon each revisit.
\textit{State Retained} counts revisits for which the historical search state remains available.
\textit{Revisit Steps} measures the average number of additional local-search steps executed after a revisit, and \textit{Reactivation Rate} measures the fraction of revisits that trigger renewed local search.
As shown in Table~\ref{tab:persistent_memory_diagnostics}, SPM-Nav retains the historical search state in all 65 Space revisits and performs no additional local search after revisiting.
In contrast, removing Persistent Memory results in an average of 2.7 additional search steps per revisit, while 36.76\% of revisits reactivate local inspection.
These observations illustrate that persistent Space states allow previously accumulated search progress to be directly reused, thereby reducing redundant inspection of already explored regions.

\paragraph{Inter-Space Portal Analysis.}
The analysis further examines whether Inter-Space Portals provide reusable connectivity across Spaces.
The \textit{w/o Portals} variant still allows the agent to move between regions using the current map and frontiers, but does not retain persistent inter-Space transition memory.
\textit{Reuse Events} counts repeated traversals of previously used Portals, while \textit{Reuse Rate} denotes the fraction of confirmed Portals that are reused at least once.
\textit{Backtracks} and \textit{Backtrack Steps} measure the number of navigation-recovery events and their execution cost, respectively.
As shown in Table~\ref{tab:portal_analysis}, SPM-Nav establishes 53 confirmed inter-Space Portals over the fixed 50 episodes.
Among them, 19 are reused, corresponding to a reuse rate of 35.85\%, with 59 reuse events in total. 
When Portal memory is removed, the number of Backtracks increases from 10 to 18, while Backtrack Steps increase from 175 to 332.
These observations illustrate that Portals not only preserve inter-Space connectivity but also enable previously established transitions to be reused during subsequent navigation and recovery, reducing the cost of repeated cross-Space transitions.
Episode-level Portal statistics are provided in Appendix~\ref{app:portal_distribution}.

\begin{wrapfigure}{r}{0.4\linewidth}
\centering
\includegraphics[width=\linewidth]{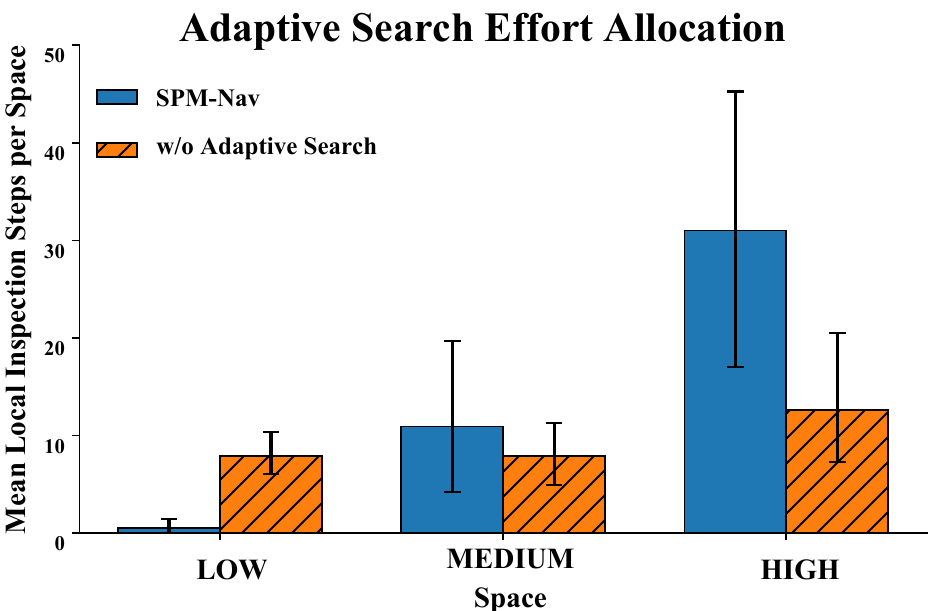}
\caption{Local search effort across Space-relevance levels.}
\label{fig:adaptive_search_effort}
\end{wrapfigure}

\subsubsection{Memory--Conditioned Adaptive Search}
 
Adaptive Space Search adjusts local search intensity according to Space relevance.
Visited Spaces are grouped into LOW-, MEDIUM-, and HIGH-relevance categories, and the number of local-search steps executed within each group is compared together with the corresponding Peek and Probe behaviors.
As shown in Fig.~\ref{fig:adaptive_search_effort}, SPM-Nav spends an average of 0.52, 10.93, and 31.00 local-search steps in LOW-, MEDIUM-, and HIGH-relevance Spaces, respectively, exhibiting a clear relevance-dependent allocation of search effort.
Peek and Probe are also concentrated primarily in MEDIUM- and HIGH-relevance Spaces.
After removing Adaptive Space Search, the corresponding average search efforts become 7.90, 7.93, and 12.60 steps, showing substantially weaker variation across relevance levels.
These observations illustrate how Adaptive Space Search uses the accumulated Space state to regulate local search effort, reducing unnecessary inspection in low-relevance regions while allocating more search resources to more relevant Spaces.
Additional analysis of connectivity-preserving inter-Space Transit is provided in Appendix~\ref{app:connectivity_transit}.

Qualitative trajectory visualizations illustrating the evolution and reuse
of the Space--Portal memory, relevance-conditioned search allocation, and
representative failure modes are provided in
Appendix~\ref{app:qualitative_analysis}.

\section{Conclusion}
 
SPM-Nav is a training-free object navigation framework that decouples transient frontier candidates from persistent region-level search states through a persistent Space--Portal Memory.
Spaces aggregate regional semantics, target evidence, and search progress, while Portals maintain reusable transitions between Spaces.
Built upon this memory, Adaptive Space Search allocates local search effort according to the accumulated regional state while preserving the connectivity required to reach downstream regions.
Experiments on three ObjectNav benchmarks, together with component ablations and mechanism analyses, show that the proposed design reduces redundant exploration, enables the reuse of inter-Space connectivity, and improves the allocation of search effort.
Overall, SPM-Nav provides a framework that shifts zero-shot object navigation from transient frontier-level decisions toward persistent region-level search memory.

\subsection*{AI use statement}

We used OpenAI's ChatGPT/Codex to assist with Chinese-to-English translation and software implementation. We additionally used these tools to edit portions of the manuscript for clarity and concision, locate and summarize relevant literature, format LaTeX and references, and check the numerical and cross-reference consistency of the manuscript. The research method and experimental protocol were determined by the authors. Generative AI was not used to generate, select, or process experimental data, and all reported measurements were obtained from experiments conducted by the authors. All AI-assisted text and code were manually reviewed, revised, and verified by the authors. Citations were checked against the original sources, and AI-assisted code was validated through author-run experiments and tests. The authors take full responsibility for the final manuscript, code, claims, and results.

\subsection*{Reproducibility statement}

Section~\ref{sec:experiments} specifies the datasets, evaluation
protocol, and metrics. Appendix~\ref{app:implementation_details}
documents the implementation and search settings, including the
open-source codebase on which SPM-Nav builds.
Appendix~\ref{app:ablation_details} describes the ablation
configurations and statistical analysis. Additional diagnostic
results are provided in Appendices~\ref{app:connectivity_transit}
and~\ref{app:portal_distribution}.
\textcolor{black}{The implementation code is currently being organized and documented and will be publicly released on GitHub upon completion.}

\bibliography{iclr2027_conference}
\bibliographystyle{iclr2027_conference}

\clearpage
\appendix

\section{Implementation Details and Search Settings}
\label{app:implementation_details}

\subsection{Codebase.}
Our implementation builds on the open-source codebase of ASCENT~\cite{gong2026stairway}. We extend its navigation and perception pipeline with Persistent Space--Portal Memory and Adaptive Space Search. The LLM-based exploration component of ASCENT is not used in our experiments.

\subsection{Perception and navigation.}
SPM-Nav processes RGB--D observations and agent poses online.
Places365 estimates room semantics; RAM extracts contextual
semantic cues; D-FINE and Grounding DINO provide object
detection; MobileSAM generates instance-level object masks;
RedNet provides semantic segmentation; and BLIP-2 supports
frontier exploration-value estimation and visual--language
target verification. Navigation goals are executed by a
pretrained DD-PPO PointNav policy.

\textcolor{black}{The target--room co-occurrence prior follows
the area-level prior in ASCENT~\cite{gong2026stairway}
and is derived offline from HM3D training-set
statistics. The same precomputed prior file is used
unchanged across HM3D-v1, HM3D-v2, and MP3D.
It is fixed before evaluation and is not updated
using validation or test episodes.}

\subsection{\textcolor{black}{Space formation, association, and stabilization.}}

When evidence of an inter-region transition is encountered, SPM-Nav initializes a provisional destination Space using the current robot position or the destination-side trajectory recorded during transition probing. Each Space maintains an entry reference, a semantic anchor, and a running centroid of its supporting observations. The entry reference remains fixed for Portal geometry and transition reasoning, whereas the semantic anchor is selected from actually visited positions inside the region and may be refined as additional evidence is accumulated. Selecting an observed position rather than a geometric mean prevents the representative anchor from falling inside obstacles or non-traversable areas.

\textbf{Space association.}
Before initializing a new Space, SPM-Nav searches for an existing Space on the same floor. For Space $S_i$, its spatial support set is defined as
\begin{equation}
    \mathcal{A}_i =
    \{\mathbf{e}_i,\mathbf{a}_i\}
    \cup \mathcal{X}_{i,\mathrm{sup}}
    \cup \mathcal{K}_i,
\end{equation}
where $\mathbf{e}_i$ and $\mathbf{a}_i$ denote its entry reference and semantic anchor, respectively, while $\mathcal{X}_{i,\mathrm{sup}}$ and $\mathcal{K}_i$ denote its supporting observation positions and keyframe locations. The spatial distance between a query position $\mathbf{x}$ and a candidate Space is
\begin{equation}
    d_i(\mathbf{x}) =
    \min_{\mathbf{u}\in\mathcal{A}_i}
    \|\mathbf{x}-\mathbf{u}\|_2.
\end{equation}
A Space is considered for association only when it is on the same floor and its spatial distance does not exceed $0.40$~m. Among spatially eligible candidates, the implementation ranks candidates using spatial distance, room-semantic divergence, centroid distance, and Space ID, in that order. Room semantics are therefore used to rank spatially plausible candidates rather than independently merging spatially separated Spaces.

\textbf{Space stabilization.}
For stabilization, let $\mathcal{X}_{i,\mathrm{sup}}(t)$ denote the set of spatially distinct supporting observation positions assigned to provisional Space $S_i$ up to time $t$. 
A new supporting observation position is added only if its distance from every existing supporting position is at least $0.20$~m.
Define
\begin{equation}
    m_i(t) = |\mathcal{X}_{i,\mathrm{sup}}(t)|,
    \qquad
    \mathrm{Span}_i(t) =
    \max_{\mathbf{x}_a,\mathbf{x}_b\in
    \mathcal{X}_{i,\mathrm{sup}}(t)}
    \|\mathbf{x}_a-\mathbf{x}_b\|_2.
\end{equation}

Let $\mathcal{R}_i(t)$ denote the three most recent accepted room-semantic distributions, and let
\begin{equation}
    \bar{p}_i(t) =
    \frac{1}{|\mathcal{R}_i(t)|}
    \sum_{p\in\mathcal{R}_i(t)}p.
\end{equation}
The semantic-support condition is
\begin{equation}
    C_{\mathrm{sem}} =
    (|\mathcal{R}_i(t)|\geq 3)
    \land
    \left(
        \max_{p\in\mathcal{R}_i(t)}
        \mathrm{JSD}(p,\bar{p}_i(t))
        \leq 0.15
    \right)
    \land
    \left(
        \max_r \bar{p}_i(t)(r)\geq 0.35
    \right).
\end{equation}

Let $\mathbf{p}_i^{\mathrm{portal}}\in\mathbb{R}^2$ denote the center of the entry Portal of Space $S_i$. The maximum distance from the entry Portal is defined as the maximum 2D Euclidean distance from this center to the supporting observation positions:
\begin{equation}
    d_i^{\mathrm{entry}}(t)=
    \max_{\mathbf{x}\in\mathcal{X}_{i,\mathrm{sup}}(t)}
    \left\|
        \mathbf{x}-\mathbf{p}_i^{\mathrm{portal}}
    \right\|_2.
    \label{eq:entry_portal_extension}
\end{equation}
It is updated monotonically as new supporting positions are added.

The strict geometric-support condition is
\begin{equation}
    G_{\mathrm{strict}} =
    (m_i(t)\geq 3)
    \land
    (\mathrm{Span}_i(t)\geq 0.60)
    \land
    \left(
        P_i=\varnothing
        \lor d_i^{\mathrm{entry}}(t)\geq 0.80
    \right),
\end{equation}
where $P_i$ denotes the associated entry Portal.

For a provisional Space associated with a confirmed Portal, an alternative geometric condition is applied:
\begin{equation}
    G_{\mathrm{portal}} =
    \mathrm{Confirmed}(P_i)
    \land C_{\mathrm{sem}}
    \land (m_i(t)\geq 3)
    \land (\mathrm{Span}_i(t)\geq 0.20)
    \land
    \left(
        d_i^{\mathrm{entry}}(t)\geq 0.40
    \right).
\end{equation}

The minimum entry-Portal distance for compact regions is determined by
\begin{equation}
    d_{\mathrm{compact}}^{\mathrm{entry}}
    =
    \max\left(
        2m_{\mathrm{cross}},
        \frac{1}{2}\delta_{\mathrm{entry}}
    \right),
\end{equation}
where $m_{\mathrm{cross}}=0.10$~m and
$\delta_{\mathrm{entry}}=0.80$~m in the default configuration, yielding
$d_{\mathrm{compact}}^{\mathrm{entry}}=0.40$~m.

A geometry-based fallback is additionally enabled when at least six supporting positions have been accumulated:
\begin{equation}
    G_{\mathrm{fallback}} =
    (m_i(t)\geq 6)
    \land
    (\mathrm{Span}_i(t)\geq 0.60)
    \land
    \left(
        P_i=\varnothing
        \lor d_i^{\mathrm{entry}}(t)\geq 0.80
    \right).
\end{equation}

The final stabilization condition is
\begin{equation}
    \boxed{
    \mathrm{Stabilize}(S_i) =
    (G_{\mathrm{strict}}\land C_{\mathrm{sem}})
    \lor G_{\mathrm{portal}}
    \lor G_{\mathrm{fallback}}.
    }
    \label{eq:space_stabilization}
\end{equation}

\textbf{Space merge-back.}
When subsequent probing indicates that a candidate transition does not separate two distinct regions, the provisional destination Space may be merged back into its source Space. This operation applies to a pending transition that has not been confirmed as an inter-Space Portal.

The destination Space must have at least three supporting semantic observations, and the source- and destination-side semantic distributions must both be available, with their Jensen--Shannon divergence no greater than 0.15. The provisional destination must also have no other Portal connections beyond its entry transition.

Upon merge-back, the provisional destination Space ID is removed, and its associated spatial and semantic records are reassociated with the source Space rather than retained as an independent region.

\subsection{Target verification.}
For each target candidate, observations are collected
from three distinct viewing directions: the initial
heading and approximately $30^\circ$ to its left and
right. Detections across these views are associated
based on category and spatial proximity. Candidate
evidence is assessed using detection confidence,
image--text similarity, and cross-view consistency.
Repeated frames captured from the same viewing
direction are treated as a single viewpoint rather
than independent observations. The aggregated
evidence is subsequently used for visual--language
target verification with BLIP-2.

\subsection{\textcolor{black}{Historical evidence scoring.}}
For a candidate region $c$, let $\mathcal{T}_c^t$ denote the set of distinct observation-step indices recorded by its associated RoomBelief node up to step $t$. The historical observation count is defined as
the number of distinct time steps at which observations
of candidate region $c$ have been recorded:
\begin{equation}
    n_c^t = |\mathcal{T}_c^t|.
\end{equation}
The historical-evidence term in Eq.~\ref{eq:candidate_relevance} is computed as
\begin{equation}
    h_c^t =
    1-\min\left(1,\frac{n_c^t}{N_{\mathrm{ref}}}\right),
    \qquad
    N_{\mathrm{ref}}=5.
    \label{eq:historical_evidence}
\end{equation}
Repeated updates associated with the same observation step are counted only once. The observation count is accumulated throughout the episode without a sliding window or temporal decay. Unlike Space-level negative evidence, this candidate-level term does not require spatial or angular separation between observations.

\subsection{\textcolor{black}{Inspection-mode selection and Probe execution.}}

For each newly initiated Portal-associated or
candidate-based inspection path, the controller first
executes a Peek action to collect additional visual
evidence. Let $q_{c,\mathrm{post}}^t$ denote the
candidate relevance recomputed using the additional
observation collected during Peek. The subsequent
inspection decision is determined by two thresholds,
$\tau_1=0.30$ and $\tau_2=0.60$:

\begin{equation}
\begin{aligned}
a_{\mathrm{init}} &= \mathrm{Peek},\\
D_{\mathrm{post}}(q_{c,\mathrm{post}}^t)
&=
\begin{cases}
\mathrm{Defer},
& q_{c,\mathrm{post}}^t < \tau_1,\\
\mathrm{Probe},
& \tau_1 \leq q_{c,\mathrm{post}}^t < \tau_2,\\
\mathrm{Search},
& q_{c,\mathrm{post}}^t \geq \tau_2.
\end{cases}
\end{aligned}
\label{eq:nominal_inspection_mode}
\end{equation}
Here, $\mathrm{Defer}$ indicates that further local
inspection is postponed at the current decision point.
These are candidate-level inspection thresholds;$\tau_1 = 0.30$ and $\tau_2 = 0.60$
although their numerical values match the Space-relevance
boundaries in Table~\ref{tab:implementation_settings},
they govern a different decision.

Once a candidate enters Search, its inspection state
is retained rather than downgraded solely due to
temporary relevance fluctuations. Probe completion
follows a separate transition-validation procedure.

Peek observes the candidate from viewing offsets of
$-30^\circ$, $0^\circ$, and $+30^\circ$. 
Probe evaluates candidate entry depth of $0.50$ with candidate goals selected within a $0.50$~m search radius. 
The configured Probe viewing offsets of
$-45^\circ$, $0^\circ$, and $+45^\circ$ are quantized
by the discrete turning actions to
$-60^\circ$, $0^\circ$, and $+60^\circ$, respectively.

If no safe Probe goal can be generated, the controller
follows the corresponding fallback behavior. When no
formal Portal is available, the candidate proceeds to
Search. When an existing Portal is subject to the
applicable inspection cooldown, further inspection is
deferred. The active Space is updated only after the
corresponding inter-Space traversal is confirmed.

\subsection{\textcolor{black}{Search parameters.}}
Table~\ref{tab:implementation_settings} lists the principal settings. The Space-relevance update uses the current observation with weight $\lambda=0.30$ and the previous estimate with weight $0.70$.

\subsection{Space priority and search-budget accounting.}
The Space priority is updated through the state-dependent hysteresis mapping in Eq.~\ref{eq:space_priority}. Its complete transition rule is
\begin{equation}
    Q(s,z^-)=
    \begin{cases}
        \mathrm{HIGH},
        & z^-=\mathrm{HIGH}\land s\geq0.50,\\
        \mathrm{LOW},
        & z^-=\mathrm{LOW}\land s\leq0.40,\\
        \mathrm{HIGH},
        & s\geq0.60,\\
        \mathrm{LOW},
        & s\leq0.30,\\
        \mathrm{MEDIUM},
        & \text{otherwise}.
    \end{cases}
    \label{eq:priority_hysteresis}
\end{equation}
where $z^-$ denotes the previous priority state. The initial priority is set to MEDIUM before the first relevance-based update.

The local-search budget is determined by the current Space priority:
\begin{equation}
    B(z_i^t)=
    \begin{cases}
        0, & z_i^t=\mathrm{LOW},\\
        12, & z_i^t=\mathrm{MEDIUM},\\
        30, & z_i^t=\mathrm{HIGH}.
    \end{cases}
    \label{eq:priority_budget}
\end{equation}

The consumed local-search counter $L_i^t$ records budget-counted local-search steps associated with Space $S_i$. It is incremented when the local Search controller dispatches a selected frontier goal. Probe operations executed through the VERIFY or LOCAL\_TRANSIT modes also consume local-search budget. In contrast, Peek operations, Backtracking, and ordinary navigation goals are not counted toward $L_i^t$.

Transit maintains a separate budget of 20 steps. A LOCAL\_TRANSIT operation consumes both the local-search budget and the Transit budget, whereas ordinary Portal-guided Transit consumes only the Transit budget.

When the Space priority changes, the allocated budget $B(z_i^t)$ is updated according to the new priority, while the previously consumed count $L_i^t$ is retained. The consumed local-search count is persistently associated with the Space identity and is retained upon revisiting the same Space. The remaining budget is computed according to Eq.~\ref{eq:remaining_budget}.

\subsection{\textcolor{black}{Negative evidence and early stopping.}}

A target-presence score is computed from the
filtered target-class detections. 
Let $u_t^{\mathrm{target}}$ denote the target-presence score:

\begin{equation}
u_t^{\mathrm{target}} =
\begin{cases}
\displaystyle
\max_{k\in\mathcal{D}_t^{\mathrm{target}}}s_{t,k},
& \mathcal{D}_t^{\mathrm{target}}\neq\varnothing,\\
0, & \text{otherwise},
\end{cases}
\end{equation}

where $\mathcal{D}_t^{\mathrm{target}}$ contains
the target-class detection candidates and $s_{t,k}$
denotes their confidence scores.

An observation is considered valid negative evidence
when the agent is not in the Backtracking phase,
$u_t^{\mathrm{target}}<0.20$, and the valid-depth
fraction satisfies
$\rho_t^{\mathrm{depth}}\geq0.30$.

For each Space $S_i$, two separate sets of independent
negative observations are maintained:
$\mathcal{H}_i^t$ for viewing directions and
$\mathcal{X}_{i,\mathrm{neg}}^t$ for observation positions.
A new viewing direction is added only when its angular
separation from all previously recorded directions is
at least $25^\circ$. Similarly, a new observation
position is added only when its Euclidean distance
from all previously recorded positions is at least
$0.50$~m.

The corresponding counts are
\begin{equation}
N_i^t=|\mathcal{H}_i^t|,
\qquad
M_i^t=|\mathcal{X}_{i,\mathrm{neg}}^t|.
\end{equation}

The priority-dependent early-stopping condition is
\begin{equation}
    \mathrm{Stop}_i^t =
    \begin{cases}
        N_i^t\geq3,
        & z_i^t=\mathrm{LOW},\\
        N_i^t\geq5,
        & z_i^t=\mathrm{MEDIUM},\\
        N_i^t\geq6\land M_i^t\geq2,
        & z_i^t=\mathrm{HIGH}.
    \end{cases}
    \label{eq:negative_stopping}
\end{equation}

Local inspection terminates when the negative-evidence
stopping condition is satisfied or the remaining
local-search budget is exhausted. Termination of local
inspection does not imply termination of inter-region
navigation. The agent may still follow a confirmed
Portal to reach an unexplored or relevant downstream
Space.

\subsection{Parameter Categories and Default Settings.}
\textcolor{black}{For clarity, the parameters of SPM-Nav are grouped into three categories according to their roles. Algorithmic hyperparameters govern relevance estimation, adaptive search allocation, and stopping decisions. Geometric and perception thresholds define spatial association, Space stabilization, and observation validity. Execution and evaluation settings specify low-level inspection actions and benchmark evaluation constraints, respectively. Table~\ref{tab:implementation_settings} summarizes the default values used throughout our experiments.}

\begin{table}[t]
\centering
\scriptsize
\caption{Implementation, algorithmic, geometric, and
evaluation settings of SPM-Nav.}
\label{tab:implementation_settings}
\begin{tabular}{p{0.49\linewidth}p{0.39\linewidth}}
\toprule
\multicolumn{2}{l}{\textit{Algorithmic Hyperparameters}} \\
\midrule
Candidate-relevance weights $(w_r,w_o,w_v,w_h)$
& $(0.55,0.25,0.10,0.10)$ \\

Space-relevance EWMA weight $\lambda$
& 0.30 \\

Target--room prior Top-$K$ / threshold
& 3 / 0.15 \\

Space-relevance boundaries
& 0.30 / 0.60 \\

Local-search budgets (LOW/MEDIUM/HIGH)
& 0 / 12 / 30 steps \\

Negative-view stopping counts (LOW/MEDIUM/HIGH)
& 3 / 5 / 6 \\

Maximum exit-discovery turns
& 4 \\

\midrule
\multicolumn{2}{l}{\textit{Geometric and Perception Thresholds}} \\
\midrule
Minimum spatially distinct observations
& 3 \\

Trajectory span
& $\geq 0.60$ m \\

Observation extension beyond entry region
& $\approx 0.80$ m \\

Maximum JSD
& 0.15 \\

Dominant room probability
& $\geq 0.35$ \\

Geometric support fallback
& 6 supporting positions \\

Space association radius
& $\approx 0.40$ m \\

negative-observation separation
& 0.50 m / $25^\circ$ \\

Negative-evidence target-presence threshold
& 0.20 \\

Minimum valid-depth fraction
& 0.30 \\

\midrule
\multicolumn{2}{l}{\textit{Execution and Evaluation Settings}} \\
\midrule
Peek viewing offsets
& $-30^\circ, 0^\circ, +30^\circ$ \\

Probe entry depth
& 0.50 m \\

Maximum episode length
& 500 steps \\

Success distance
& 1.0 m \\

\bottomrule
\end{tabular}
\end{table}

\section{Ablation and Statistical Details}
\label{app:ablation_details}

\paragraph{Matched Baseline Configuration.}

\textcolor{black}{The matched LLM-free frontier baseline is derived from the ASCENT codebase by disabling its LLM-based exploration component and removing SPM-specific persistent Space states, Portal records, and memory-conditioned Adaptive Space Search. 
It retains the same pretrained perception models and
checkpoints, including MobileSAM, the target verification
module, the target--room prior, online mapping, frontier
extraction, and the DD-PPO PointNav policy as SPM-Nav.
The baseline selects exploration targets using the frontier-based strategy. All other evaluation settings are identical to those of SPM-Nav. The original ASCENT is included for architectural reference, while the controlled comparison is conducted between the matched baseline and full SPM-Nav. Table~\ref{tab:matched_baseline_components} summarizes their configurations.
}

\begin{table*}[t]
\centering
\small
\caption{Comparison of the original ASCENT, the matched LLM-free
frontier baseline, and full SPM-Nav. Checkmarks indicate the
presence of the corresponding components.}
\label{tab:matched_baseline_components}
\resizebox{\textwidth}{!}{%
\begin{tabular}{lccc}
\toprule
\textbf{Component} &
\textbf{ASCENT} &
\textbf{Matched Frontier Baseline} &
\textbf{Full SPM-Nav} \\
\midrule

\multicolumn{4}{l}{\textit{Perception and Navigation Pipeline}} \\
Places365 room semantics
    & \checkmark & \checkmark & \checkmark \\
RAM object context
    & \checkmark & \checkmark & \checkmark \\
D-FINE and Grounding DINO detection
    & \checkmark & \checkmark & \checkmark \\
MobileSAM segmentation
    & \checkmark & \checkmark & \checkmark \\
RedNet semantic segmentation
    & \checkmark & \checkmark & \checkmark \\
BLIP-2 vision-language component
    & \checkmark & \checkmark & \checkmark \\
Target-room prior
    & \checkmark & \checkmark & \checkmark \\
Online mapping and frontier extraction
    & \checkmark & \checkmark & \checkmark \\
DD-PPO PointNav policy
    & \checkmark & \checkmark & \checkmark \\

\midrule
\multicolumn{4}{l}{\textit{Exploration and Memory Mechanisms}} \\
LLM-based Coarse-to-Fine Exploration
    & \checkmark & $\times$ & $\times$ \\
Persistent Space-level search states
    & $\times$ & $\times$ & \checkmark \\
Persistent Portal records
    & $\times$ & $\times$ & \checkmark \\
Adaptive Space Search
    & $\times$ & $\times$ & \checkmark \\

\bottomrule
\end{tabular}%
}
\end{table*}

\paragraph{Core-component Ablations}

The \textit{w/o Persistent Memory} variant retains Space identities,
geometry, and Portal topology but does not restore accumulated search
state upon a Space revisit. 
\textcolor{black}{The \textit{w/o Portals} variant removes persistent inter-Space Portal representation and Portal-conditioned navigation, while retaining general inter-region movement through the current map and frontiers, as well as trajectory-based navigation recovery. Thus, this ablation evaluates the joint contribution of persistent Portal representation and its associated control mechanisms, rather than isolating Portal storage alone.}
The \textit{w/o Adaptive Search}
variant disables adaptive budgets and progressive Peek/Probe inspection,
using a uniform 30-step local-search budget.

\paragraph{Paired Statistical Analysis.}
\textcolor{black}{To assess the statistical reliability of the core-component ablations, we compare each variant with full SPM-Nav on the same HM3D-v2 evaluation episodes. Differences in SPL and executed steps are computed as $\Delta M=M_{\mathrm{ablated}}-M_{\mathrm{Full}}$, with 95\% confidence intervals estimated from 10,000 episode-level paired bootstrap resamples. Differences in SR are evaluated using the two-sided exact McNemar test based on discordant episode pairs. The resulting paired statistics are reported in Table~\ref{tab:paired_core_ablation}.}

\begin{table}[t]
\centering
\small
\caption{Paired statistical analysis of core-component
ablations on HM3D-v2. $\Delta M$ is computed as
$M_{\mathrm{ablated}}-M_{\mathrm{Full}}$.
$n_{10}$ and $n_{01}$ denote episodes where full SPM-Nav
succeeds but the ablated variant fails, and vice versa,
respectively.}
\label{tab:paired_core_ablation}
\begin{tabular}{lccccc}
\toprule
Variant
& $\Delta$SPL [95\% CI]
& $\Delta$Steps [95\% CI]
& $(n_{10},n_{01})$
& McNemar $p$ \\
\midrule
w/o Persistent Memory
& $-0.40$ [$-1.11,+0.29$]
& $+13.40$ [$+9.44,+17.48$]
& $(41,24)$
& 0.0464 \\

w/o Portals
& $-2.00$ [$-2.79,-1.23$]
& $+16.02$ [$+11.29,+20.84$]
& $(70,23)$
& $1.10\times10^{-6}$ \\

w/o Adaptive Search
& $-1.20$ [$-2.49,+0.07$]
& $+8.00$ [$+0.82,+14.99$]
& $(68,48)$
& 0.0773 \\
\bottomrule
\end{tabular}
\end{table}

\section{Connectivity-Preserving Transit}
\label{app:connectivity_transit}

A Space with limited value for further local inspection may still provide access to unexplored regions. We evaluate this mechanism on the same fixed 50-episode subset randomly sampled from the HM3D-v1 validation set. 
To isolate the role of connectivity-preserving Transit, the \textit{w/o Connectivity Preservation} variant disables exit-oriented traversal when further local inspection is deemed unnecessary, while retaining Space--Portal memory and the other search mechanisms. Here, Transit refers to exit-oriented inter-Space movement executed by the same low-level navigation policy as other navigation goals.
The ablated variant retains ordinary map- and
frontier-based navigation, so downstream Spaces
may still be reached through these remaining
navigation behaviors.
On this subset, the downstream-Space reachability
rate is 73.42\% in SPM-Nav, including 73.33\%
for LOW-relevance source Spaces. Without
connectivity-preserving Transit, the corresponding
rates decrease to 2.13\% and 2.38\%, respectively.
Furthermore, SPM-Nav reaches 36 distinct downstream
Spaces, compared with only 1 in the ablation.
These results demonstrate that connectivity-preserving
Transit enables continued inter-Space exploration
after local inspection terminates.

\textcolor{black}{This analysis complements the \textit{w/o Portals} ablation: the latter removes persistent Portal representation and Portal-conditioned control, whereas this variant retains the complete Space--Portal Memory and specifically disables exit-oriented Transit.}

\begin{figure}[h]
\centering
\includegraphics[width=0.5\linewidth]
{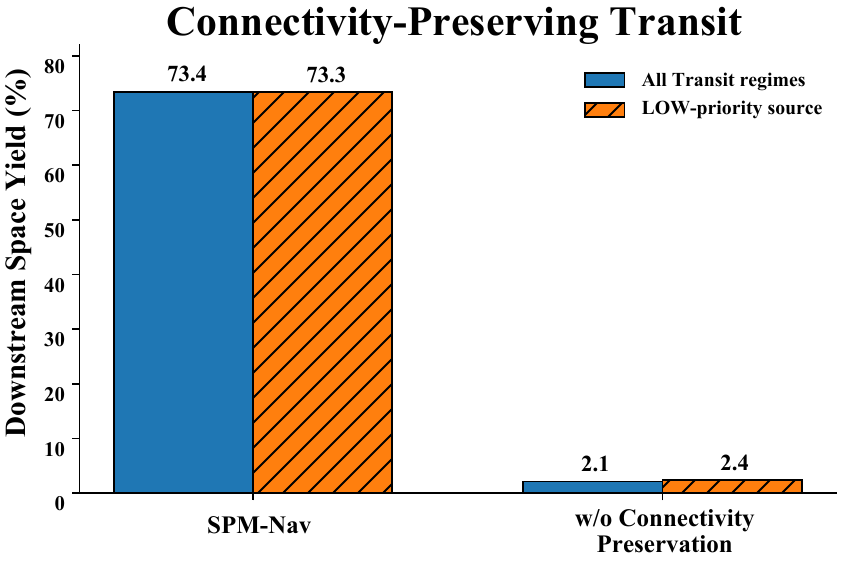}
\caption{Downstream Space reachability with and without
connectivity-preserving Transit on the fixed 50-episode HM3D-v1 subset.}
\label{fig:connectivity_transit}
\end{figure}

\section{Portal Distribution Across Episodes}
\label{app:portal_distribution}

Table~\ref{tab:portal_episode_distribution_appendix} reports confirmed
inter-Space Portals per episode on the fixed 50-episode HM3D-v1 subset.
The count excludes stair Portals. Of the $22$ episodes without a
confirmed inter-Space Portal, $4$ terminate before a valid Space is
established and $18$ visit only one Space. Every episode that visits
multiple Spaces records at least one confirmed inter-Space Portal.

\begin{table}[h]
\centering
\caption{Distribution of confirmed inter-Space Portals across the fixed
50-episode HM3D-v1 diagnostic subset.}
\label{tab:portal_episode_distribution_appendix}
\begin{tabular}{ccc}
\toprule
\textbf{Portals per episode} & \textbf{Episodes} & \textbf{Fraction} \\
\midrule
0 & 22 & 44\% \\
1 & 14 & 28\% \\
2 & 7  & 14\% \\
3 & 4  & 8\% \\
4 & 2  & 4\% \\
5 & 1  & 2\% \\
\midrule
Total & 50 & 100\% \\
\bottomrule
\end{tabular}
\end{table}

\section{\textcolor{black}{Parameter Sensitivity Analysis}}
\label{app:parameter_sensitivity}
 
\subsection{Experimental Protocol}

We evaluate parameter sensitivity on the full 1,000-episode HM3D-v2 benchmark. We adopt a group-wise one-factor-at-a-time (OAT) design, varying one scalar parameter or one predefined coupled parameter group at a time, while keeping all remaining settings at their default values. All configurations use the same episodes and evaluation protocol to enable paired comparisons. 
We examine selected key parameters governing: (1) Space construction and association; (2) relevance estimation and adaptive search; and (3) negative-evidence accumulation and early stopping. Two alternative settings are evaluated for each parameter or parameter group, with the complete configurations reported in Table~\ref{tab:app_sensitivity_settings}. Average executed steps are interpreted jointly with SR, since fewer steps may also result from premature episode termination.

\begin{table}[t]
\centering
\scriptsize
\caption{Parameter configurations for sensitivity
analysis. Bold values indicate the default settings. The relevance weights are ordered as $(w_r, w_o, w_v, w_h)$, while both search budgets and stopping counts follow the LOW/MEDIUM/HIGH order.}
\label{tab:app_sensitivity_settings}
\resizebox{\linewidth}{!}{
\begin{tabular}{llccc}
\toprule
Component & Parameter & Alternative 1 & Default & Alternative 2 \\
\midrule
Space Construction
& Association radius
& 0.30 m & \textbf{0.40 m} & 0.50 m \\
& Trajectory span
& 0.50 m & \textbf{0.60 m} & 0.70 m \\
& Maximum Room-Semantic JS divergence
& 0.10 & \textbf{0.15} & 0.20 \\
\midrule
Relevance Estimation
& Relevance weights
& (0.65, 0.20, 0.075, 0.075)
& \textbf{(0.55, 0.25, 0.10, 0.10)}
& (0.45, 0.25, 0.15, 0.15) \\
& EWMA $\lambda$
& 0.15 & \textbf{0.30} & 0.45 \\
& Priority boundaries
& (0.25, 0.55)
& \textbf{(0.30, 0.60)}
& (0.35, 0.65) \\
\midrule
Adaptive Search
& Search budgets (LOW/MED/HIGH)
& (0, 10, 24)
& \textbf{(0, 12, 30)}
& (0, 14, 36) \\
\midrule
Negative Evidence
& Negative-observation separation
& (0.40 m / 20$^\circ$)
& \textbf{(0.50 m / 25$^\circ$)}
& (0.60 m / 30$^\circ$) \\
& Target-presence threshold
& 0.15 & \textbf{0.20} & 0.25 \\
& Stopping counts (LOW/MED/HIGH)
& (2, 4, 5)
& \textbf{(3, 5, 6)}
& (4, 6, 7) \\
\bottomrule
\end{tabular}}
\end{table}

\subsection{Space Construction and Association}

As shown in Table~\ref{tab:app_space_sensitivity_results1}, we examine three parameters governing Space construction and association: the spatial association radius, trajectory span, and maximum room-semantic Jensen--Shannon (JS) divergence.

The association radius controls the spatial range for matching observations to existing Spaces. Increasing it from 0.30 m to 0.50 m slightly improves SR from 82.9\% to 83.1\% and SPL from 36.7\% to 37.0\%, while reducing average steps from 230.47 to 224.63. Both alternatives yield lower SR and SPL and require more steps than the default configuration.

The trajectory span determines the minimum spatial coverage required for Space stabilization. Reducing it to 0.50 m yields an SR of 83.3\% and an SPL of 37.2\%, compared with 82.8\% and 36.8\% at 0.70 m. The corresponding average steps increase from 222.31 to 231.76 as the required coverage becomes larger.

The Maximum Jensen–Shannon divergence (JSD) controls the allowable semantic variation among observations associated with a provisional Space. A threshold of 0.10 results in an SR of 82.7\% and an SPL of 36.6\%, compared with 83.2\% and 37.1\% at 0.20. The corresponding average steps are 233.42 and 225.58, respectively.

\begin{table}[t]
\centering
\scriptsize
\caption{Navigation performance under different
Space construction and association settings
on the 1,000-episode HM3D-v2 benchmark.}
\label{tab:app_space_sensitivity_results1}
\resizebox{0.8\linewidth}{!}{
\begin{tabular}{llccc}
\toprule
Parameter & Setting & SR (\%)
& SPL (\%)
& Avg. Steps \\  
\midrule
Default & --
& 83.8 & 37.6 & 218.17 \\
Association radius & 0.30 m
& 82.9 & 36.7 & 230.47 \\
Association radius & 0.50 m
& 83.1 & 37.0 & 224.63 \\
Trajectory span & 0.50 m
& 83.3 & 37.2 & 222.31 \\
Trajectory span & 0.70 m
& 82.8 & 36.8 & 231.76 \\
Maximum JSD & 0.10
& 82.7 & 36.6 & 233.42 \\
Maximum JSD & 0.20
& 83.2 & 37.1 & 225.58 \\
\bottomrule
\end{tabular}}
\end{table}

\subsection{Relevance Estimation and Adaptive Search}

As shown in Table~\ref{tab:app_relevance_sensitivity2}, we evaluate four parameter groups governing regional relevance estimation and adaptive search: candidate-relevance weights, the Space-relevance EWMA coefficient, priority boundaries, and local-search budgets.
We compare two alternative normalized relevance-weight configurations. The semantic-heavy configuration assigns greater importance to room semantics, whereas the evidence/history-heavy configuration increases the contributions of direct visual evidence and historical information. Both configurations yield similar performance, with SR ranging from 83.3\% to 83.5\% and SPL from 37.1\% to 37.2\%, indicating limited sensitivity to the tested weight variations.
The EWMA coefficient $\lambda$ controls the relative contribution of current observations and historical relevance estimates. The setting of 0.15 yields slightly higher SR and SPL than 0.45 (83.5\% vs. 83.2\% and 37.3\% vs. 37.0\%), with fewer average steps (216.29 vs. 222.64).
The priority boundaries determine the assignment of LOW, MEDIUM, and HIGH search priorities. Lower boundaries (0.25/0.55) yield a higher SR of 84.0\%, compared with 82.9\% under 0.35/0.65, but also increase average steps from 211.72 to 225.37.
Finally, increasing the local-search budgets from (0,10,24) to (0,14,36) improves SR from 82.5\% to 84.2\% and SPL from 36.7\% to 37.2\%, while increasing average steps from 207.51 to 232.18. This reflects the trade-off between local search effort and target discovery.

\begin{table}[t]
\centering
\scriptsize
\caption{Sensitivity of relevance estimation and
adaptive search parameters on HM3D-v2.}
\label{tab:app_relevance_sensitivity2}
\resizebox{0.8\linewidth}{!}{
\begin{tabular}{llccc}
\toprule
Parameter & Setting
& SR (\%)
& SPL (\%)
& Avg. Steps \\
\midrule
Default & --
& 83.8 & 37.6 & 218.17 \\
Relevance weights & Semantic-heavy
& 83.3 & 37.1 & 220.46 \\
Relevance weights & Evidence/history-heavy
& 83.5 & 37.2 & 217.83 \\
EWMA $\lambda$ & 0.15
& 83.5 & 37.3 & 216.29 \\
EWMA $\lambda$ & 0.45
& 83.2 & 37.0 & 222.64 \\
Priority boundaries & 0.25/0.55
& 84.0 & 37.3 & 225.37 \\
Priority boundaries & 0.35/0.65
& 82.9 & 37.1 & 211.72 \\
Search budgets & 0/10/24
& 82.5 & 36.7 & 207.51 \\
Search budgets & 0/14/36
& 84.2 & 37.2 & 232.18 \\
\bottomrule
\end{tabular}}
\end{table}

\subsection{Negative Evidence and Early Stopping}

As shown in Table~\ref{tab:app_negative_sensitivity3}, we examine three parameter groups governing negative-evidence accumulation and local-search termination: negative-observation separation, target-presence threshold, and stopping counts.
The negative-observation separation criterion determines whether observations from different positions or viewing directions can be counted independently. Relaxing the criterion to 0.40 m / 20$^\circ$ reduces average steps to 204.63 but decreases SR to 82.4\%. Conversely, the stricter setting of 0.60 m / 30$^\circ$ increases average steps to 235.41 and SR to 84.2\%.
The target-presence threshold determines whether an observation qualifies as negative evidence. A lower threshold of 0.15 imposes a stricter criterion for counting negative observations, yielding an SR of 84.0\% and an SPL of 37.4\%, with 234.28 average steps. Increasing the threshold to 0.25 allows more observations to qualify as negative evidence, reducing average steps to 205.76, but also lowering SR to 82.5\% and SPL to 36.3\%.
We further vary the stopping counts for LOW-, MEDIUM-, and HIGH-relevance Spaces. Reducing the counts to (2,4,5) lowers average steps to 198.35, but also decreases SR to 80.9\%. Increasing them to (4,6,7) raises SR to 84.3\%, at the cost of 240.62 average steps. These results highlight the trade-off between early termination and sufficient regional inspection.

\begin{table}[t]
\centering
\scriptsize
\caption{Sensitivity of negative-evidence and
early-stopping parameters on HM3D-v2.}
\label{tab:app_negative_sensitivity3}
\resizebox{0.8\linewidth}{!}{
\begin{tabular}{llccc}
\toprule
Parameter & Setting
& SR (\%)
& SPL (\%)
& Avg. Steps \\
\midrule
Default & --
& 83.8
& 37.6
& 218.17 \\
Negative-observation separation & 0.40 m / 20$^\circ$
& 82.4
& 36.2
& 204.63 \\
Negative-observation separation & 0.60 m / 30$^\circ$
& 84.2
& 37.2
& 235.41 \\
Target-presence threshold & 0.15
& 84.0
& 37.4
& 234.28 \\
Target-presence threshold & 0.25
& 82.5
& 36.3
& 205.76 \\
Stopping counts & 2/4/5
& 80.9
& 36.0
& 198.35 \\
Stopping counts & 4/6/7
& 84.3
& 37.2
& 240.62 \\
\bottomrule
\end{tabular}}
\end{table}

Across the alternative settings, Space construction and association parameters exhibit relatively small performance variations, with SR ranging from 82.7\% to 83.3\%, SPL from 36.6\% to 37.2\%, and average steps from 222.31 to 233.42. Relevance estimation and adaptive search parameters show moderate variations, with SR ranging from 82.5\% to 84.2\%, SPL from 36.7\% to 37.3\%, and average steps from 207.51 to 232.18. In comparison, negative-evidence and early-stopping parameters exhibit the largest variations, with SR ranging from 80.9\% to 84.3\%, SPL from 36.0\% to 37.4\%, and average steps from 198.35 to 240.62.

\section{Qualitative Analysis of Navigation Trajectories}
\label{app:qualitative_analysis}
\subsection{Mechanism-Focused Analysis}
\label{app:qualitative_mechanisms}
\begin{figure*}[t]
    \centering
    \includegraphics[width=\textwidth]{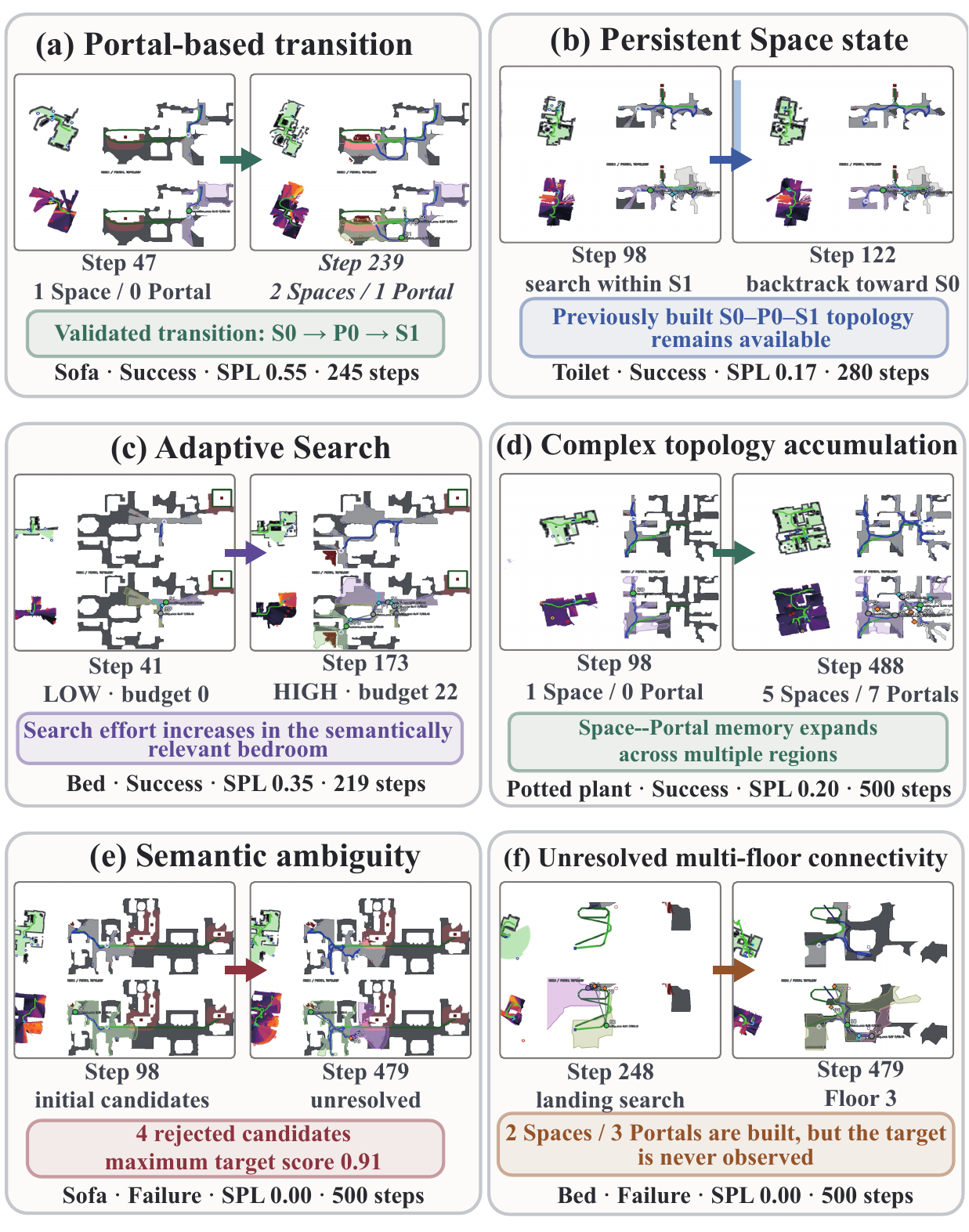}
    \caption{
    \textbf{Qualitative analysis of SPM-Nav navigation trajectories.}
    (a)--(c) illustrate Portal-based inter-Space connectivity, persistent Space
    states during backtracking, and relevance-conditioned Adaptive Search.
    (d)--(f) show long-horizon Space--Portal accumulation and representative
    failure cases involving semantic ambiguity and incomplete multi-floor exploration.
    Space and Portal counts denote discovered memory entities rather than traversal counts.
    }
    \label{fig:qualitative_trajectories}
\end{figure*}

Figures~\ref{fig:qualitative_trajectories}(a)--(c) illustrate the three core
mechanisms of SPM-Nav: Portal-based inter-Space connectivity, persistent Space
states across backtracking, and relevance-conditioned Adaptive Search.
In Fig.~\ref{fig:qualitative_trajectories}(a), the discovered Space--Portal structure expands from a single Space to two Spaces connected by a validated Portal, forming $S_0 \rightarrow P_0 \rightarrow S_1$ and illustrating persistent inter-Space connectivity. In Fig.~\ref{fig:qualitative_trajectories}(b), the agent searches in $S_1$ and subsequently backtracks toward $S_0$, while the previously established $S_0$--$P_0$--$S_1$ structure remains available, illustrating persistence across revisits and recovery. Figure~\ref{fig:qualitative_trajectories}(c) shows the effect of Adaptive Search: a LOW-relevance region receives no local search budget, whereas a HIGH-relevance bedroom is assigned substantially more search effort before the target is found.

Figures~\ref{fig:qualitative_trajectories}(d)--(f) further illustrate
long-horizon topology accumulation and representative failure modes.
In Fig.~\ref{fig:qualitative_trajectories}(d), the discovered Space--Portal structure grows from a single Space to a multi-region structure with five Spaces and seven Portals, showing progressive accumulation of regional connectivity over a long episode. The relatively low SPL also indicates that a more extensive Space--Portal structure does not necessarily imply efficient navigation. In Fig.~\ref{fig:qualitative_trajectories}(e), four high-scoring target candidates are rejected, preventing premature stopping but revealing remaining challenges in semantic ambiguity and confidence calibration. In Fig.~\ref{fig:qualitative_trajectories}(f), the agent explores multiple floors and establishes two Spaces and three Portals but never observes the target, reflecting the combined difficulty of floor-level coverage, target visibility, and incomplete regional exploration. These examples provide qualitative illustrations of the proposed mechanisms, while their overall effects are evaluated quantitatively in the ablation and mechanism analyses.

\subsection{Paired Comparison with ASCENT}
\label{app:paired_qualitative_ascent}

\begin{figure*}[t]
    \centering
    \includegraphics[width=\textwidth]{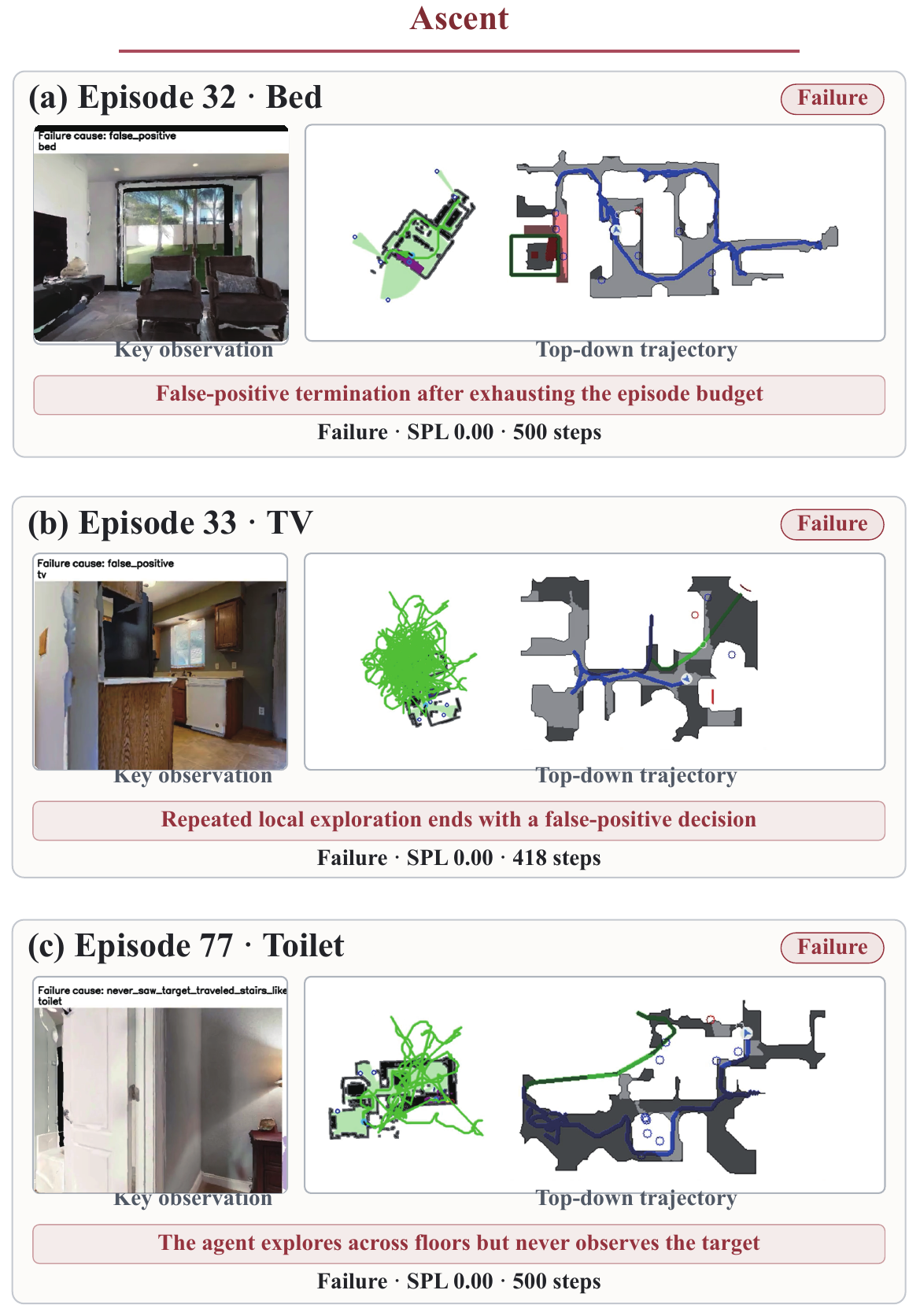}
    \caption{
\textbf{ASCENT trajectories on three selected paired episodes.}
Episodes 32 and 33 terminate with recorded false-positive failures, while
Episode 77 exhausts the episode budget without observing the target.
The corresponding SPM-Nav runs are shown in
Fig.~\ref{fig:spmnav_paired_examples}.
    }
    \label{fig:ascent_paired_examples}
\end{figure*}

\begin{figure*}[t]
    \centering
    \includegraphics[width=\textwidth]{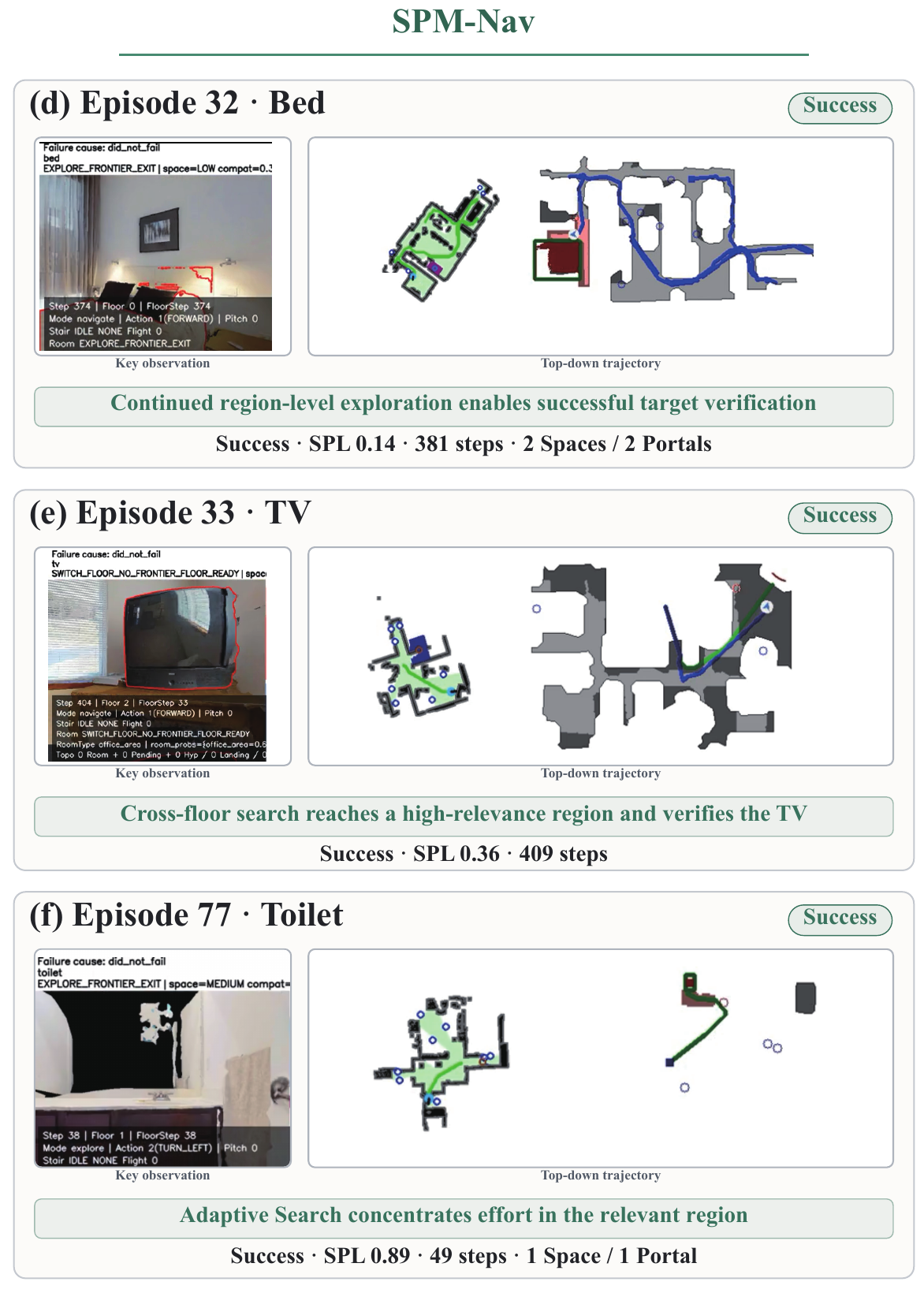}
    \caption{
\textbf{SPM-Nav trajectories on the same paired episodes as
Fig.~\ref{fig:ascent_paired_examples}.}
SPM-Nav successfully verifies the target in all three selected cases.
Episodes 32--33 illustrate continued exploration after ambiguous observations,
while Episode 77 highlights relevance-conditioned Adaptive Search.
Space and Portal counts denote discovered memory entities rather than
traversal counts.
    }
    \label{fig:spmnav_paired_examples}
\end{figure*}

Figures~\ref{fig:ascent_paired_examples} and~\ref{fig:spmnav_paired_examples}
present a paired qualitative comparison between ASCENT and SPM-Nav on three
selected episodes with identical scene, episode, and target specifications.
The examples are intended to illustrate representative navigation behaviors
rather than to provide statistical evidence. Figure~\ref{fig:ascent_paired_examples}
shows the failure trajectories of ASCENT, while
Fig.~\ref{fig:spmnav_paired_examples} shows the corresponding successful
trajectories of SPM-Nav on the same tasks.

Episodes 32 and 33 mainly highlight recovery from ambiguous semantic evidence.
In Episode 32, ASCENT exhausts the episode budget and terminates with a
false-positive failure, whereas SPM-Nav continues region-level exploration and
eventually verifies the bed. In Episode 33, ASCENT exhibits repeated local
exploration and again ends with a false-positive failure, while SPM-Nav reaches
a higher-relevance region through continued cross-floor search and successfully
verifies the TV. These two examples qualitatively suggest that persistent
Space--Portal state together with continued target verification can prevent an
isolated ambiguous observation from irreversibly dominating the subsequent
search process.

Episode 77 highlights a different advantage. ASCENT extends exploration across
floors without ever observing the toilet and ultimately exhausts the 500-step
budget. In contrast, SPM-Nav succeeds in 49 steps with an SPL of 89\%. As the
agent moves into increasingly relevant regions, Adaptive Search raises the local
search budget and concentrates search effort where the target is more likely to
appear. This example therefore provides a direct qualitative illustration of
relevance-conditioned search allocation. Overall, these cases complement the
aggregate quantitative results by visualizing how persistent regional state,
continued verification, and adaptive budget allocation affect navigation
behavior in individual episodes.

\end{document}